\PassOptionsToPackage{capitalize}{cleveref}
\documentclass[10pt,twocolumn,letterpaper]{article}

\usepackage[pagenumbers]{cvpr} 
\usepackage{booktabs}
\usepackage{multirow}
\usepackage{makecell}
\usepackage{tabularx}
\usepackage[table]{xcolor}
\definecolor{cvprblue}{rgb}{0.21,0.49,0.74}
\usepackage[pagebackref,breaklinks,colorlinks,allcolors=cvprblue]{hyperref}
\usepackage{colortbl}
\usepackage{graphicx}
\usepackage{amssymb}
\usepackage{tikz}
\usepackage{pifont}  
\definecolor{cvprsection}{HTML}{F2F4F7} 
\definecolor{cvprours}{HTML}{E6F2FA}   
\definecolor{sectbg}{HTML}{F2F4F7}
\definecolor{oursbg}{HTML}{E6F2FF}
\definecolor{tabheader}{HTML}{EBE6DF} 
\definecolor{tabsection}{HTML}{F5F4F0}
\definecolor{tabours}{HTML}{FEF3C7}
\definecolor{imgbest}{HTML}{FEF3C7}
\definecolor{vidbest}{HTML}{EDE9FE}
\newcommand{\venue}[1]{\,{\scriptsize\textcolor{gray!75}{[#1]}}}

\usepackage{multirow}

\newcommand{\greencheck}{}%
\DeclareRobustCommand{\greencheck}{%
  \tikz\fill[scale=0.4, color=green]
  (0,.35) -- (.25,0) -- (1,.7) -- (.25,.15) -- cycle;%
}
\newcommand{\xmark}{\ding{55}}%

\newcommand{\myfirstpara}[1]{\noindent \textbf{#1.}}
\newcommand{\mypara}[1]{\vspace{0.2em} \myfirstpara{#1}}

\usepackage{bibunits}
\usepackage{cleveref}
\crefname{appendix}{Sec.}{Secs.}
\Crefname{appendix}{Section}{Sections}

\title{Beyond People and Vehicles: Generalizable Video\\ Re-Identification of Everyday Objects}

\author{
Susim Roy \qquad Nikhil Kumar Jangamreddy \qquad Vishal M. Patel\\
 \hspace{-9mm} Johns Hopkins University
}

\begin{document}
\maketitle
\begin{abstract}
Re-identification (ReID) has advanced substantially for predefined classes such as persons and vehicles, yet open-world video analysis demands generic object ReID without prior knowledge of object category. This is exemplified by everyday objects carried by people, where the same object instance may reappear with a different carrier and at a different range. Existing object ReID benchmarks and generalizable methods are limited to still images, while video ReID methods typically target a single predefined class, such as person or vehicle. We introduce PAIReD, a synthetic video benchmark that pairs each object identity with different human carriers, spanning 300 identities, 21 object categories, and 1,200 video tracklets. We further propose HyperReID, which performs category-agnostic feature adaptation while preserving a shared embedding space across all objects, allowing it to generalize to unseen object categories. Specifically, it uses shared adapters to represent an unseen category as a mixture of features from known categories. Operating on localized tracklets without category labels or support examples, HyperReID achieves 42.5\% Rank-1 accuracy and 37.0\% mAP on PAIReD, relative improvements of 15.4\% and 11.4\% respectively. Moreover, when trained solely on our synthetic dataset PAIReD, HyperReID achieves the best results on real-world object ReID datasets, demonstrating strong synthetic-to-real generalization. \href{https://susimroy.github.io/PAIReD-website/}{https://susimroy.github.io/PAIReD-website}

\end{abstract}    
\section{Introduction}
\label{sec:intro}

\begin{figure}[!t]
    \centering
    \includegraphics[width=\linewidth]{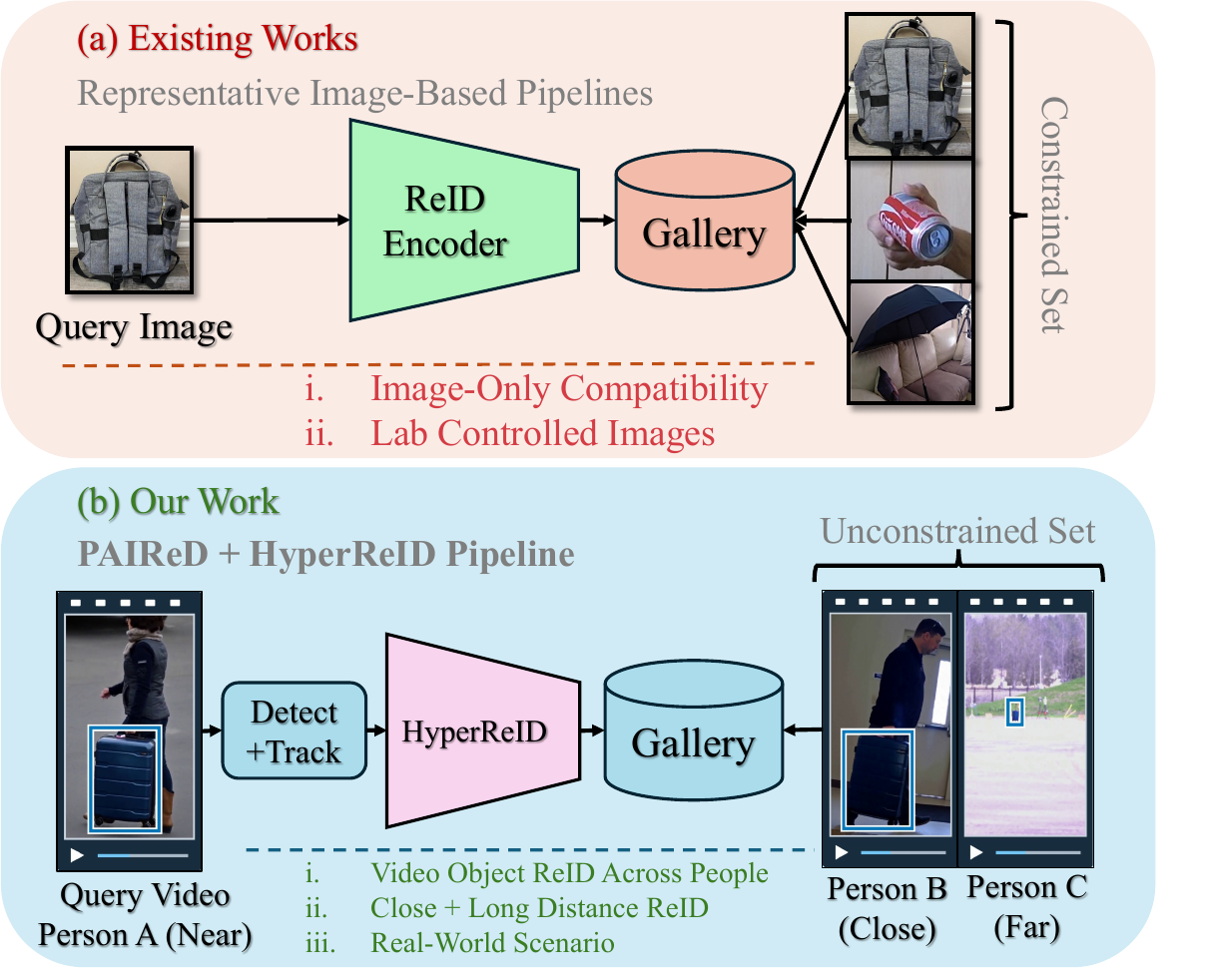}
\vskip-8pt  \caption{\textbf{Existing object ReID settings and our approach.} (a) Existing ReID methods match close-up images of standalone objects and do \textit{not} test objects in the wild. (b) Our PAIReD and HyperReID framework evaluates video ReID of objects from \textit{unseen object categories} and \textit{both close and long-range views.}}    
\label{intro_figure}
\end{figure}

Object Re-identification (ReID) matches the same individual object across non-overlapping views despite changes in viewpoint, scale, illumination, and occlusion~\cite{ye2021deep,liu2016deep}. Generalizable ReID is critical for applications such as autonomous systems, surveillance~\cite{liu2024farsight}, and e-commerce. While existing ReID work demonstrated strong generalization for persons~\cite{gong2014person,he2024instruct,ag-reid-2023-aerial-ground-person-re-identification-challenge-results} and vehicles~\cite{liu2016deep}, real-world ReID applications span far more diverse categories, such as wildlife~\cite{vcermak2024wildlifedatasets}, pets~\cite{shinoda2024petface}, products~\cite{oh2016deep} and baggage~\cite{baggage_cite}. This necessitates generalizable object ReID that can match instances of everyday objects without prior knowledge of their category.

To meet this need, recent works have introduced datasets such as CUTE~\cite{cute_dataset_neurips} and ShopID10K~\cite{huang2025vicp}, and proposed methods that generalize to unseen categories via visual prompting~\cite{huang2025vicp} and meta-learning~\cite{Chen_2026_CVPR}. Despite these advances, two important gaps remain.  First, existing datasets~\cite{cute_dataset_neurips,huang2025vicp} suffer from insufficient diversity and lack video, long-range views, and carrier variation, making it difficult to train or evaluate models that must follow an object across the people who carry it. Specifically, as shown in Table~\ref{tab_datasetdeets} and Figure~\ref{intro_figure}, datasets with unseen test categories, such as CUTE~\cite{cute_dataset_neurips} and ShopID10K~\cite{huang2025vicp}, consist largely of close-up still images of standalone objects. Surveillance and autonomous systems, in contrast, often observe objects via video at long range, where low resolution and occlusion make fine-grained details hard to resolve in a single frame. Although video ReID datasets such as MARS, LS-VID, and MEVID~\cite{zheng2016mars,li2019global,davila2023mevid} provide temporal observations, they focus only on person ReID. Meanwhile, to the best of our knowledge, no existing ReID dataset pairs the same object with different human carriers, even though everyday objects such as backpacks, suitcases, and strollers are usually carried, worn, or pushed by people.

\begin{table}[!t]
\centering
\caption{\textbf{Comparison of PAIReD against prior ReID benchmarks.} Unlike closed-category video benchmarks or static image datasets, \textbf{PAIReD} uniquely combines open-category rigid object video tracks with Close-Distance ($\text{CD}$), Long-Distance ($\text{LD}$), Low-Resolution ($\text{LR}$), and Diverse BackGround ($\text{Div.\ BG}$).}
\label{tab_datasetdeets}
\renewcommand{\arraystretch}{1.18}
\setlength{\tabcolsep}{3.2pt}
\setlength{\aboverulesep}{0pt}
\setlength{\belowrulesep}{0pt}
\resizebox{\columnwidth}{!}{%
\begin{tabular}{l cc ccccc cccc}
\toprule
\rowcolor{tabheader}
& \multicolumn{2}{c}{\textbf{Categories}} & & & & & & \multicolumn{4}{c}{\textbf{Key Attributes}} \\
\cmidrule(lr){2-3} \cmidrule(lr){9-12}
\rowcolor{tabheader}
\multirow{-2}{*}{\textbf{Dataset}} & \textbf{Seen} & \textbf{Unseen} & \multirow{-2}{*}{\textbf{Modality}} & \multirow{-2}{*}{\textbf{Type}} & \multirow{-2}{*}{\textbf{Task}} & \multirow{-2}{*}{\textbf{IDs}} & \multirow{-2}{*}{\textbf{Samples}} & \textbf{CD} & \textbf{LD} & \textbf{LR} & \textbf{Div.\ BG} \\
\midrule
\rowcolor{tabsection}
\multicolumn{12}{l}{\textit{Closed-Category ReID Benchmarks}} \\
\midrule
MARS       & 1  & \textcolor{gray!60}{--} & Video & Real      & Person     & 1.2K & 20K  & $\greencheck$ & {\color{red}\xmark} & $\greencheck$ & $\greencheck$ \\
LS-VID     & 1  & \textcolor{gray!60}{--} & Video & Real      & Person     & 300  & 600  & $\greencheck$ & {\color{red}\xmark} & $\greencheck$ & $\greencheck$ \\
MEVID      & 1  & \textcolor{gray!60}{--} & Video & Real      & Person     & 158  & 8K   & $\greencheck$ & {\color{red}\xmark} & $\greencheck$ & $\greencheck$ \\
SVReID     & 1  & \textcolor{gray!60}{--} & Video & Synthetic & CC-Person  & 333  & 1.1K & $\greencheck$ & {\color{red}\xmark} & $\greencheck$ & $\greencheck$ \\
VesselReID & 1  & \textcolor{gray!60}{--} & Image & Real      & Maritime   & 623  & 14K  & $\greencheck$ & {\color{red}\xmark} & {\color{red}\xmark} & {\color{red}\xmark} \\
\midrule
\rowcolor{tabsection}
\multicolumn{12}{l}{\textit{Open-Category Generalized ReID Benchmarks}} \\
\midrule
ShopID10K  & 7  & 27 & Image & Real      & Rigid Obj. & 10K  & 45K  & $\greencheck$ & {\color{red}\xmark} & {\color{red}\xmark} & {\color{red}\xmark} \\
CUTE       & 10 & 40 & Image & Real      & Rigid Obj. & 180  & 17K  & $\greencheck$ & {\color{red}\xmark} & {\color{red}\xmark} & {\color{red}\xmark} \\
\rowcolor{pink!30}
\textbf{PAIReD (Ours)} & \textbf{14} & \textbf{7} & \textbf{Video} & \textbf{Synthetic} & \textbf{Rigid Obj.} & \textbf{300} & \textbf{1.2K} & $\greencheck$ & $\greencheck$ & $\greencheck$ & $\greencheck$ \\
\bottomrule
\end{tabular}%
}
\end{table}

Second, existing generalizable ReID methods~\cite{jiao2023toward,huang2025vicp,Chen_2026_CVPR,wang2026categoryagnostic} either need supervision from the unseen object category or learn one representation for all categories. 
Specifically, visual prompting-based methods~\cite{jiao2023toward,huang2025vicp} adapt to a novel category only when provided with support examples at test time, which may be unavailable at deployment. Methods that avoid such support~\cite{Chen_2026_CVPR,wang2026categoryagnostic} instead learn a single representation shared by all categories, although the cues that identify an instance differ between two categories (e.g., those that distinguish two backpacks differ from those that distinguish two strollers). Moreover, all these methods operate on still images, whereas existing video ReID methods~\cite{tfclip,zhang2024cross,hamobe-hierarchical-and-adaptive-mixture-of-biometric-experts-for-video-based-person-reid} target person ReID only. Generalization to unseen categories and video-based object ReID have therefore not been addressed within a single approach.

To address the first gap, we introduce \textbf{PAIReD} (\textbf{P}erson-\textbf{A}ssociated \textbf{I}nstance \textbf{Re}-I\textbf{D}entification), a synthetic video benchmark for object ReID across different human carriers. Reference-guided video generation inserts each object instance, defined by a reference image, into real footage of different carriers and scenes. 
PAIReD contains $300$ object identities across $21$ categories and $1{,}200$ tracklets. Its open-category protocol trains on $14$ categories and evaluates queries from $7$ held-out categories. The source videos span urban multi-camera scenes, close-range footage, and long-range footage captured at $500$-$1000\,\mathrm{m}$. 


To address the second gap, we propose \textbf{HyperReID}, which performs category-agnostic feature adaptation without category labels or support examples. It uses shared adapters to represent an unseen category as a mixture of features from known categories. The adapters can thus emphasize the cues that distinguish instances of the estimated category, while all the tracklets share the sample-mixed component, ensuring that query and gallery features remain directly comparable. In summary, our contributions are:
\begin{enumerate}[leftmargin=*]
    \item We introduce \textbf{PAIReD}, a synthetic video benchmark that pairs object instances with different human carriers. Its videos span multi-camera urban scenes and long-range views, and its open-category protocol evaluates on categories held out from training.
    \item We propose \textbf{HyperReID} with two novel modules, namely, \textit{Prototype-Guided Category Estimation} (PGCE), which softly assigns each tracklet to the training categories, and \textit{Compositional Weight-Space Adaptation} (CWSA), which uses a hypernetwork to generate a small category-specific component of the shared adapters and mixes these components according to this assignment.

    \item To generalize to unseen object categories, 
    we train with hidden-category episodes, which hide some training categories in each batch so that their tracklets must be represented by the remaining ones, and category-assignment calibration, which prevents overconfident assignment of unfamiliar objects to a known object category.
    
    \item We benchmark image and video ReID methods on PAIReD, where HyperReID achieves $42.5\%$ Rank-1 accuracy and $37\%$ mAP, with relative improvements of $\textbf{15.4\%}$ and $\textbf{11.4\%}$ respectively. Trained solely on PAIReD videos, it also achieves the best results on the rendered ISAR dataset and real-world CORe50, EgoObjects datasets, demonstrating strong synthetic-to-synthetic and synthetic-to-real generalization.
\end{enumerate}

\section{Related Work}
\begin{figure*}[!t]
    \centering
    \includegraphics[width=\textwidth]{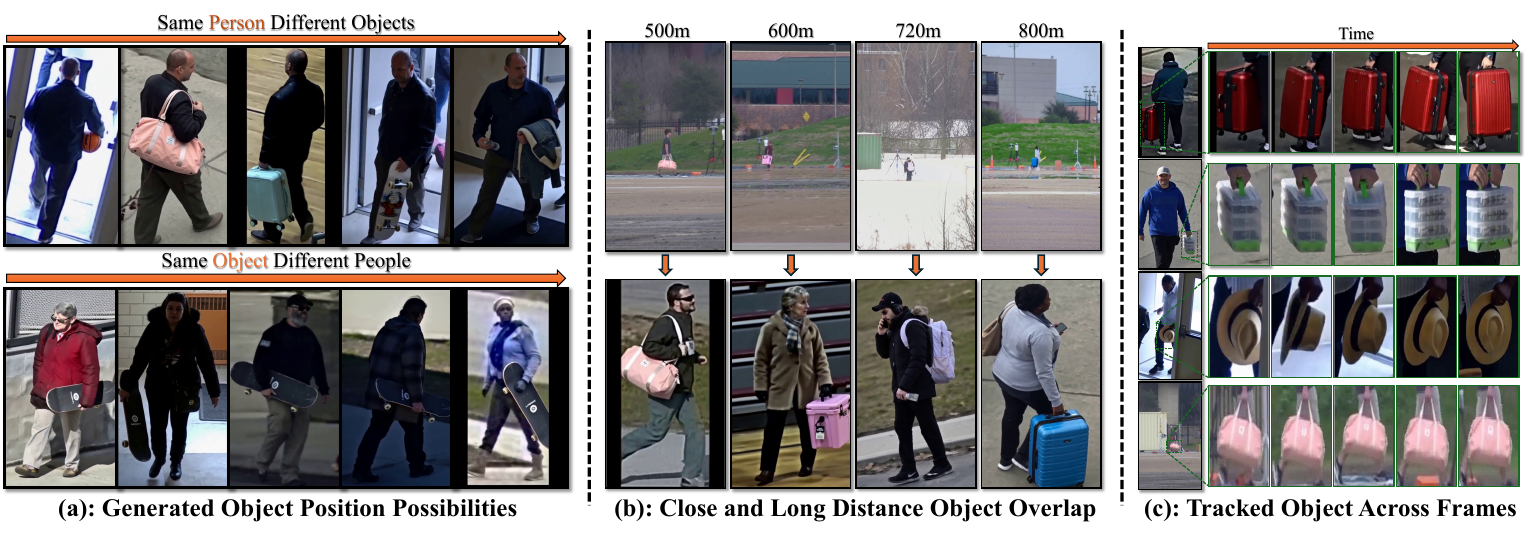} 
\vskip-10pt      \caption{\textbf{Qualitative Visualization of the PAIReD dataset.}} \textbf{(a)} The same person with different objects (top) and the same object with different people (bottom), against varied backgrounds. \textbf{(b)} Four cases in which different individuals carry the same object at different distances and in different weather. \textbf{(c)} We demonstrate our open-category tracking results with the per-frame object detector.
    \label{dataset_samples}
\end{figure*}
\mypara{ReID Benchmarks and Synthetic Data}
Video ReID benchmarks such as MARS, LS-VID, and MEVID~\cite{zheng2016mars,li2019global,davila2023mevid} focus only on persons. Object benchmarks with unseen test categories, CUTE~\cite{cute_dataset_neurips} and ShopID10K~\cite{huang2025vicp}, consist largely of close-up still images of standalone objects, without long-range or low-resolution views (Table~\ref{tab_datasetdeets}). CORe50~\cite{lomonaco2017core50} and EgoObjects~\cite{zhu2023egoobjects} offer egocentric video and vary capture conditions, but lack long-range views, while ISAR~\cite{gorlo2024isar} and FoundYou~\cite{trivigno2026foundyou} couple instance ReID with segmentation. Synthetic data offers control over variation that is costly to collect, such as changes in range, human carriers, and viewpoints. Person ReID has used it for camera-style transfer~\cite{Zhong_2018_CVPR}, pose-normalized generation~\cite{Qian_2018_ECCV}, diffusion-generated identities~\cite{zhang2025viperson}, and synthetic-to-real video benchmarks~\cite{zhang2025synthetic}. To our knowledge, no existing ReID benchmark pairs the same object with different human carriers. Our PAIReD dataset uses reference-guided video generation to place the same object in real footage from different carriers at both close and long ranges, and evaluates on held-out object categories.

\mypara{Generalizable Object ReID}
For generalization to unseen categories, visual prompting methods~\cite{jiao2023toward,huang2025vicp} adapt using labeled support examples from the target category, which may be unavailable at deployment time. Requiring no such support, the meta-learning approach MGOR~\cite{Chen_2026_CVPR} and the category-agnostic approach~\cite{wang2026categoryagnostic} instead use a single representation across all categories, even though the cues that identify an instance vary by category. All of these methods operate on still images, whereas video ReID methods~\cite{tfclip,zhang2024cross,hamobe-hierarchical-and-adaptive-mixture-of-biometric-experts-for-video-based-person-reid,yang2026sas,lin2026skeletons} target person ReID only. Our HyperReID method takes video tracklets as input and performs category-agnostic feature adaptation, without category labels or support examples.

\mypara{Hypernetworks and Conditional Adaptation} Hypernetworks generate the weights of another network~\cite{ha2017hypernetworks}. In ReID, DIMN~\cite{song2019generalizable} predicts identity-classifier weights from gallery images; elsewhere, hypernetworks generate or merge adapters, often low-rank~\cite{hu2022lora}, for language tasks~\cite{karimi2021parameter,lv2024hyperlora}, synthesized-image detection~\cite{cao2024hyperdet}, and video-conditioned vision-language inference~\cite{suri2026frames2lora}. In contrast, HyperReID shares the adapter's low-rank projections across tracklets and varies only a small component, a convex mixture of hypernetwork-generated category-specific weights, so query and gallery descriptors stay directly comparable. Episodic domain generalization simulates distribution shift within source data~\cite{3504035.3504462,Li_2019_ICCV}; HyperMix~\cite{Mehta2023HyperMixOD} mixes generated classifier parameters, and DA-MergeLoRA~\cite{reid2026damergelora} withholds the pseudo-target adapter during training. Our hidden-category episodes extend episodic training to category composition by hiding training categories per batch, without inner-loop updates or second-order gradients.
\section{The PAIReD Dataset}
\begin{figure*}[!t]
    \centering
    \includegraphics[width=1\textwidth]{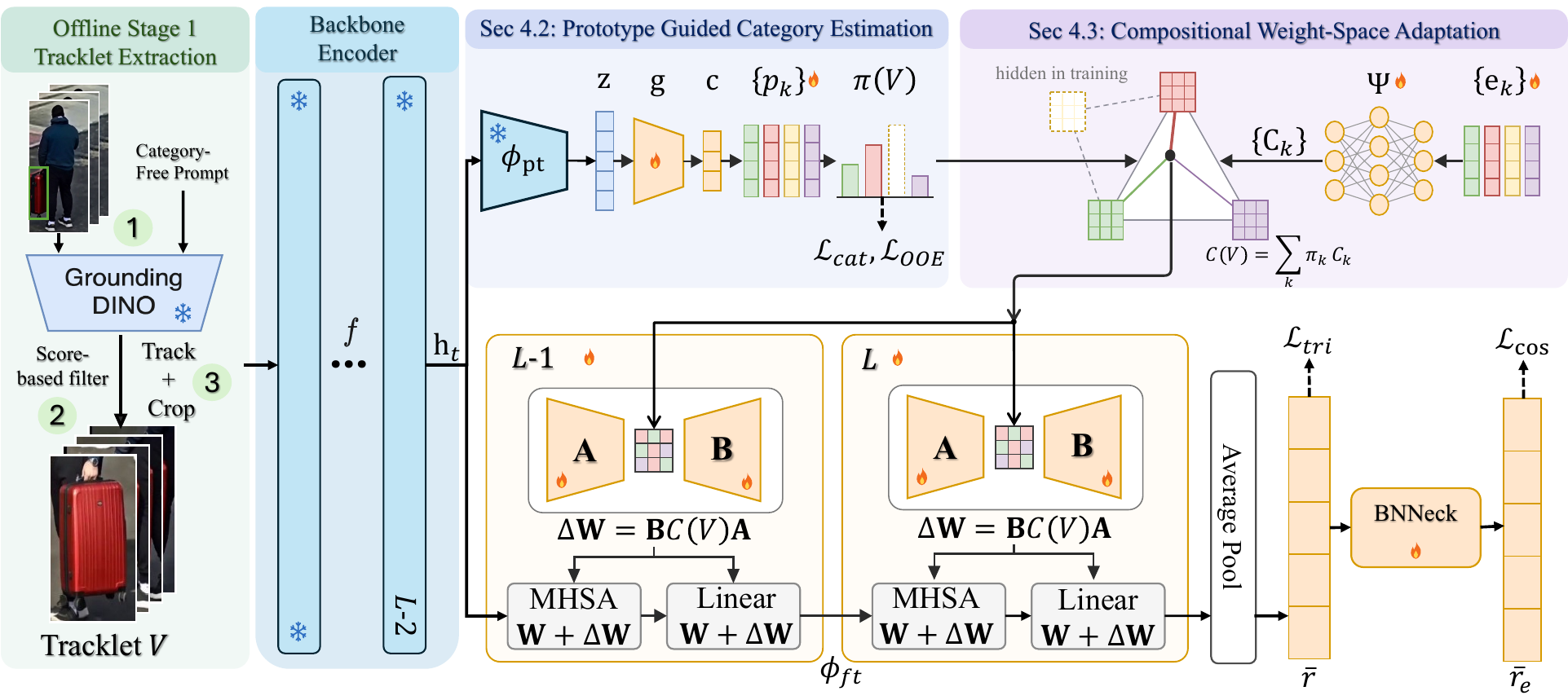}
  \vskip-10pt  
\caption{\textbf{Overview of HyperReID.} \textbf{Stage~1 (left):} An object tracklet $V$ is extracted by Grounding DINO detection, filtering, and tracking, then encoded by a frozen stem $f$. \textbf{PGCE, top middle:} The frozen-branch ($\phi_{\mathrm{pt}}$) descriptor is matched against category prototypes $\{\mathbf{p}_k\}$, giving the soft category assignment $\boldsymbol{\pi}(V)$. \textbf{CWSA, top right and bottom:} A hypernetwork $\Psi$ maps category embeddings $\{\mathbf{e}_k\}$ to category-specific components $\{C_k\}$, which $\boldsymbol{\pi}(V)$ mixes into $C(V)$. This mixture modulates the shared low-rank adapters of the adapted branch $\phi_{\mathrm{ft}}$ via $\Delta\mathbf{W}=\mathbf{B}\,\mathbf{C}(V)\,\mathbf{A}$. Dashed elements are used only in training (hidden-category masking); layer indices $(\ell,m)$ are omitted.}
  
    \label{architecture}
\end{figure*}
We construct a synthetic video object re-identification dataset by inserting real product instances into real person
videos. Unlike other synthetic datasets~\cite{zhang2025synthetic}, we use existing vision-language models and controllable generative models to create synthetic videos. The videos include overlapping people, occluded and distractor objects, and diverse backgrounds and lighting conditions. Statistics, splits, and evaluation protocols are in the Supplementary (\cref{dataset_details}).

\subsection{Dataset Generation Procedure}
\textbf{Discriminative Instance Sampling.} Each object instance is a specific product instance of ShopID10K~\cite{huang2025vicp}, from which we keep the 21 categories most commonly associated with people. ShopID10K has multiple images for each instance, but most are in unusual orientations or displays, making the instance hard to recognize. Such views suffice for still-image ReID, but as a reference for generation, they can change the identity of the generated object. Thus, as the instance’s \emph{reference
image}, we select an image whose CLIP~\cite{pmlr-v139-radford21a} similarity with
\textit{“a ⟨category⟩”} is at least $0.3$. This filter removes packaging shots and off-category views. \\
\textbf{Diverse Video Sampling.} We sample 104 videos from MEVID~\cite{davila2023mevid}, which provides identities across multiple cameras, outfits, and backgrounds. For each carrier, we sample random tracklets of 2-15s at 30 fps. Each video of an object instance uses a distinct MEVID person, preferring tracklets from cameras not yet used for that instance, so the videos of an instance differ in person, outfit, camera, and scene. We also use BRIAR~\cite{cornett2023briar}, which provides long-range, elevated-view, whole-body footage. BRIAR clips last 5- 15 s and are captured at distances of 500-1000 m. \\
\textbf{Instruction-Guided Reference-to-Video Generation.} To synthesize realistic person-object interactions while preserving authentic surveillance dynamics, we adopt the reference-to-video editing workflow of MiniMax-H3~\cite{minimaxh3}. The generator is conditioned jointly on a source carrier tracklet, an object reference image, and a structured category-specific prompt. The prompt instructs it to attach the exact reference instance naturally to the carrier, with coherent motion throughout the sequence, and to preserve the carrier's biometric identity, clothing, gait trajectory, camera viewpoint, standoff distance, and native scene background. Each sequence is generated at $512{\times}896$ resolution over $124$ frames at $24\,\text{fps}$ by standardizing the 2-15 s input clip.
\subsection{Analysis of PAIReD}
Building on the scalable data generation pipeline described above,~\cref{dataset_samples} showcases the diversity of samples generated by PAIReD.\\
\textbf{Person and Object Position Diversity.} Each object is paired with several distinct carriers, drawn with uniform probability. The carrier may move and face in any direction, and the object is attached accordingly. The object does not necessarily appear in the hand but wherever it is natural; for example, a hat can be worn or carried, as the category-specific prompt specifies. \\
\textbf{Camera Distance.} ReID at a distance has mainly been explored in the aerial-ground setting \cite{grolleau2026vital,nguyen2025ag,nguyen2025person}. The same difficulty arises at ground level when the nearest sensor is far from the object of interest. To simulate this setting, we include data samples of object instances at long distances, where the objects suffer from both motion blur and sensor light distortion.\\
\textbf{Category-Free Detection.} With no prior information about the object category, we localize the object with a generic prompt (Supplementary ~\cref{stage1}). This results in partially occluded or noisy detections that mimic real-world conditions, rather than clean, contiguous views.
\vspace{-1.5mm}
\section{HyperReID Pipeline}
To overcome the limitations of existing work on open-category ReID, we propose the HyperReID framework as shown in \cref{architecture}. Next, we describe the preliminary stage 1. \\
\textbf{Stage 1.} We first extract object crop sequences from full-frame videos without category labels. We run Grounding DINO~\cite{liu2024groundingdino} per frame using a category-free prompt (``\textit{person . carried object . handheld object . worn item . pushed object .}'') and filter object candidates by spatial proximity and scale relative to the localized carrier. A bidirectional tracker then seeds from the highest-confidence detection and links candidates based on score and IoU continuity to produce padded crops. See Supplementary (\cref{stage1}) for more details.
\subsection{Problem Description}
Let $\mathcal{D}=\{(V_i,y_i,k_i)\}_i$ denote object tracklets with $V_i$ being the current video tracklet, $y_i\in\{1,\dots,N\}$ being the identity of the instance and the category $k_i\in \mathcal{S}_{\text{train}} = \{1,\dots,K\}$. We learn an embedding that groups tracklets of the same physical object across carriers, cameras, and domains, assuming each instance $y_i$ has a unique physical origin, i.e., excluding duplicate products or object handoffs. At test time, the model matches queries from unseen categories $\mathcal{S}_{\text{test}}$ ($\mathcal{S}_{\text{train}}\cap \mathcal{S}_{\text{test}} = \emptyset$) against a gallery containing distractors from held-out seen-category instances, without category labels.

This setting involves both \emph{semantic shift} from novel categories and \emph{covariate shift} across viewpoints and distances. Standard out-of-distribution methods~\cite{10.1007/s11263-024-02117-4, kumar2022finetuning, wortsman2022robust} typically address one of the two shifts and are not designed to capture fine-grained instance cues. Consequently, our framework must jointly (1) \textit{preserve general object knowledge} against fine-tuning forgetting, while balancing the tradeoff between (2) \textit{specializing to instance cues} and (3) \textit{maintaining a unified embedding space} so that specialized transforms remain mutually comparable. ~\cref{sec:4.2} addresses (1) by learning category-level semantics and ~\cref{sec:CWSA} addresses (2) and (3).
\subsection{Prototype-Guided Category Estimation}\label{sec:4.2}
Given an input tracklet $V = \{x_t\}_{t=1}^{T}$ of $T$ frames, a shared frozen stem $f$ (the first $L-2$ of the $L$ backbone blocks) extracts intermediate frame representations $\mathbf{h}_t = f(x_t) \in \mathbb{R}^{M \times D}$ with $M$ tokens of dimension $D$, which feed into two parallel branches, a frozen branch $\phi_{\mathrm{pt}}$ and a trainable instance adaptive branch $\phi_{\mathrm{ft}}$. To prevent fine-tuning drift from corrupting open-world semantic priors, we use PGCE to drive category routing through the frozen branch and pool its output across frames to obtain a tracklet-level descriptor $\mathbf{z} = \phi_{\mathrm{pt}}(\{\mathbf{h}_t\}_{t=1}^{T}) \in \mathbb{R}^{D}$. These raw pretrained features $\mathbf{z}$ capture broad visual appearance rather than identifying category structure, so we project them into a compact routing code $\mathbf{c} \in \mathbb{R}^{d}$ via a lightweight projection head $g(\cdot)$:
{\setlength{\abovedisplayskip}{4pt}
 \setlength{\belowdisplayskip}{4pt}
 \setlength{\jot}{1pt}
\begin{gather}
    \mathbf{c} = g(\mathbf{z}) = \mathrm{Linear}\big(\mathrm{LayerNorm}(\mathbf{z})\big) \in \mathbb{R}^{d}.
    \label{eq:routing_code}
\end{gather}
}
To relate an arbitrary object tracklet to the $K$ known training categories without requiring test-time category labels, we introduce a bank of learnable category prototypes $\mathcal{P} = \{\mathbf{p}_k\}_{k=1}^{K}$, where each $\mathbf{p}_k \in \mathbb{R}^{d}$. We compute the cosine similarity $s_k$ between the routing code $\mathbf{c}$ and each prototype $\mathbf{p}_k$ and apply a softmax with temperature $\boldsymbol{\tau}$ to obtain a soft category assignment vector $\boldsymbol{\pi}(V)$ as follows:
{\setlength{\abovedisplayskip}{4pt}
 \setlength{\belowdisplayskip}{4pt}
 \setlength{\jot}{1pt}
\begin{gather}
    \pi_k(V) = \frac{\exp(s_k/\tau)}{\sum_{j=1}^{K}\exp(s_j/\tau)}, \qquad
    s_k = \frac{\mathbf{c}^{\top}\mathbf{p}_k}{\|\mathbf{c}\|_2\,\|\mathbf{p}_k\|_2}.
    \label{eq:soft_assign}
\end{gather}
}
Here, $\boldsymbol{\pi}(V) = [\pi_1(V), \dots, \pi_K(V)]^{\top}$ quantifies the tracklet's affinity across all $K$ known categories.\\
Trained naively, this procedure would quickly collapse to one-hot category assignments, biasing each tracklet toward its own ground-truth category $k_i$. At test time, however, a tracklet from an unseen category must be parameterized by a mixture of the known categories. To mitigate this issue, we introduce two complementary strategies during training: \emph{hidden-category episodes} and \emph{category-assignment calibration} for unfamiliar objects.\\
\textbf{Hidden Category Episodes.} In every training batch, we sample a random subset $\mathcal{H}$ containing $25\%$ of the categories present in the batch with at least one hidden and at least one visible category and remove their bases by re-normalizing the soft assignment of \cref{eq:soft_assign} over the remaining visible categories:
{\setlength{\abovedisplayskip}{4pt}
 \setlength{\belowdisplayskip}{4pt}
 \setlength{\jot}{1pt}
\begin{gather}
  \pi_k^{\mathcal{H}}(V) = \frac{\mathbf{1}[k \notin \mathcal{H}]\,\pi_k(V)}{\sum_{j \notin \mathcal{H}}\pi_j(V)}.
  \label{eq3}
\end{gather}
}
The masking in \cref{eq3} is applied only during training. At test time, $\mathcal{H}=\emptyset$, so \cref{eq3} reduces to \cref{eq:soft_assign}, and the full assignment over all $K$ categories is used for adapter composition in \cref{sec:CWSA}.

While this is inspired by episodic domain generalization~\cite{3504035.3504462,Li_2019_ICCV} and out-of-episode training~\cite{Mehta2023HyperMixOD}, it requires no inner-loop updates, no second-order gradients, and no additional forward passes. \\
\textbf{Category Assignment Calibration.} Tracklets of unfamiliar objects can receive overconfident, peaked assignments on arbitrary seen categories. Tracklets of the hidden categories $\mathcal{H}$ are natural out-of-episode outliers relative to the visible categories $\mathcal{V} = \{1, \dots, K\} \setminus \mathcal{H}$, so we use them to teach the router to express uncertainty. Specifically, we pair each visible-category tracklet $V_i$ ($k_i \in \mathcal{V}$) in the batch with a randomly sampled hidden-category tracklet $V_j$ ($k_j \in \mathcal{H}$). With a mixing coefficient $\lambda \in [0, 1]$, we interpolate both their frozen-branch embeddings and their target distributions:
$\bar{\mathbf{z}} = \lambda\,\mathbf{z}_i + (1-\lambda)\,\mathbf{z}_j$ and $\bar{\mathbf{t}} = \lambda\,\mathbf{1}_{k_i} + (1-\lambda)\,\mathbf{u}_{\mathcal{V}}$,
where $\mathbf{1}_{k_i}$ is the one-hot vector for $k_i$ and $\mathbf{u}_{\mathcal{V}}$ is the uniform distribution over $\mathcal{V}$. Passing $\bar{\mathbf{z}}$ through the projection head $g(\cdot)$ and the masked softmax of \cref{eq3} gives the calibrated assignment $\bar{\boldsymbol{\pi}}^{\mathcal{H}}$. We then minimize the out-of-episode cross-entropy over all visible-hidden pairs $\Omega$:
\begin{equation}
\mathcal{L}_{\mathrm{OOE}} = -\frac{1}{|\Omega|}\sum_{(i,j)\in\Omega}\sum_{k\in\mathcal{V}} \bar{t}_k \log \bar{\pi}_k^{\mathcal{H}}.
\label{eq:ooe}
\end{equation}
As the proportion of the unfamiliar tracklet $(1-\lambda)$ increases, $\mathcal{L}_{\mathrm{OOE}}$ smoothly drives the assignment toward uniformity over $\mathcal{V}$.
\subsection{Compositional Weight-Space Adaptation}
\label{sec:CWSA}
The soft category assignment $\boldsymbol{\pi^{\mathcal{H}}}(V)$ only provides a category-level descriptor; the adapted branch $\phi_{\mathrm{ft}}$ uses it to condition instance-discriminative features. To do this, we associate each training category $k \in \{1, \dots, K\}$ with a learnable category embedding $\mathbf{e}_k \in \mathbb{R}^{d_h}$. A shared hypernetwork $\Psi: \mathbb{R}^{d_h} \rightarrow \mathbb{R}^{d_c}$, parameterized as a two-layer MLP, maps each category embedding to a category-specific component $C_k \in \mathbb{R}^{d_c}$:
{\setlength{\abovedisplayskip}{4pt}
 \setlength{\belowdisplayskip}{4pt}
 \setlength{\jot}{1pt}
\begin{gather}
    C_k = \Psi(\mathbf{e}_k) = \mathrm{Linear}\Big(\mathrm{GELU}\big(\mathrm{Linear}(\mathbf{e}_k)\big)\Big),
    \label{eq:hyper_basis}
\end{gather}
}
where $d_c$ denotes the dimension of the adapter parameters. Given an input tracklet $V$, its adapter parameters $C(V) \in \mathbb{R}^{d_c}$ are computed as a convex combination of the $K$ category bases, weighted by the soft assignment scores of \cref{eq3}: $C(V) = \sum_{k=1}^{K} \pi_{k}^{\mathcal{H}}(V)\, C_{k}$. Since $C(V)$ is linear in the assignment $\pi_{k}^{\mathcal{H}}$, mixing category assignments is equivalent to interpolating in weight space. Every tracklet's adapter therefore lies within the convex hull $\mathrm{conv}(\{C_k\}_{k=1}^{K})$ of the category components, so all tracklets are embedded by members of a single, bounded family of transforms rather than by unrelated category-specific ones. This keeps their representations anchored to a common metric space in which they remain mutually comparable. \\
With these anchors, now consider a target linear layer $m$ in block $\ell$ of the adapted branch $\phi_{\mathrm{ft}}$ with weight $\mathbf{W}_{\ell,m} \in \mathbb{R}^{d_{\mathrm{out}} \times d_{\mathrm{in}}}$ and bias $\mathbf{b}_{\ell,m} \in \mathbb{R}^{d_{\mathrm{out}}}$. Whereas standard LoRA~\cite{hu2022lora} applies a static low-rank update via two trainable factors, we parameterize the residual update via a tri-factorization consisting of a shared input down-projection $\mathbf{A}_{\ell,m} \in \mathbb{R}^{r \times d_{\mathrm{in}}}$, a tracklet-conditioned matrix $\mathbf{C}_{\ell,m}(V) \in \mathbb{R}^{r \times r}$ (the corresponding part of $C(V)$), and a shared output up-projection $\mathbf{B}_{\ell,m} \in \mathbb{R}^{d_{\mathrm{out}} \times r}$, with rank $r \ll \min(d_{\mathrm{in}}, d_{\mathrm{out}})$. Given an input token $\mathbf{u} \in \mathbb{R}^{d_{\mathrm{in}}}$, the adapted layer computes:
\begin{equation}
    \mathbf{y} = \mathbf{W}_{\ell,m}\mathbf{u} + \mathbf{b}_{\ell,m} + \mathbf{B}_{\ell,m}\mathbf{C}_{\ell,m}(V)\mathbf{A}_{\ell,m}\mathbf{u},
    \label{eq:hyperlora}
\end{equation}
where $\mathbf{A}_{\ell,m}$ and $\mathbf{B}_{\ell,m}$ are learned globally and shared across all tracklets, so only the core $C(V)$ varies per tracklet. In each of the two blocks of $\phi_{\mathrm{ft}}$, we apply \cref{eq:hyperlora} to the first linear layer of the MLP. In each block's multi-head self-attention (MHSA) layer, we likewise adapt the query and value projections while keeping the key projection frozen. Given a token $\mathbf{u}$, the adapted projections are:
\begin{equation}
\begin{aligned}
    \mathbf{q} &= \mathbf{W}_q\mathbf{u} + \mathbf{B}_q\mathbf{C}_q(V)\mathbf{A}_q\mathbf{u}, \\
    \mathbf{v} &= \mathbf{W}_v\mathbf{u} + \mathbf{B}_v\mathbf{C}_v(V)\mathbf{A}_v\mathbf{u},
\end{aligned}
\label{eq:attention_adapters}
\end{equation}
where $\mathbf{A}_q, \mathbf{A}_v$ and $\mathbf{B}_q, \mathbf{B}_v$ are shared low-rank projections and $\mathbf{C}_q(V), \mathbf{C}_v(V) \in \mathbb{R}^{r \times r}$ are tracklet-conditioned matrices. Standard LoRA applies an identical update to every input, and generating the full update with a hypernetwork risks mapping different categories into disjoint subspaces; our trifactorization instead enables category-conditioned modulation via $\mathbf{C}_{\ell,m}(V)$ while restricting residual updates to the shared row and column subspaces of $\mathbf{A}_{\ell,m}$ and $\mathbf{B}_{\ell,m}$.
\subsection{Overall Objective Function}
In $\phi_{\mathrm{ft}}$, all frames of a clip share one set of adapters. Temporal average pooling and a BNNeck~\cite{9025455} give the final features $\mathbf{\bar{r}_e}=\mathrm{BN}(\bar{r})$, where $\mathbf{\bar{r}}=\frac{1}{T}\sum_{t=1}^{T}\mathbf{r}_t$ and $\mathbf{r}_t=\phi_{\mathrm{ft}}\big(\mathbf{h}_t;C(V))$.
The training objective combines instance and category terms as:
{\setlength{\abovedisplayskip}{4pt}
 \setlength{\belowdisplayskip}{4pt}
 \setlength{\jot}{1pt}
\begin{gather}
\mathcal{L}_{\mathrm{cat}} = -\log\pi_{k_i}(V_i), \label{eq:cat} \\
\mathcal{L} = \underbrace{\mathcal{L}_{\mathrm{cos}}+\mathcal{L}_{\mathrm{tri}}}_{\mathrm{instance}}+\underbrace{\mathcal{L}_{\mathrm{cat}}+\beta\,\mathcal{L}_{\mathrm{OOE}}}_{\mathrm{category}}. \label{eq:total}
\end{gather}}
\textbf{Instance and Category losses.}
We apply CosFace~\cite{wang2018cosface} ($\mathcal{L}_{\mathrm{cos}}$) on the embedding $\bar{\textbf{r}}_e$ over the $N$ training identities, and batch-hard triplet loss~\cite{hermans2017defense} ($\mathcal{L}_{\mathrm{tri}}$) on $\bar{\textbf{r}}$. $\mathcal{L}_{\mathrm{cat}}$ is the cross-entropy between the unmasked assignment of \cref{eq:soft_assign}  and the category label over all $K$ categories; it is applied to every tracklet of the batch,
including those whose category is hidden in the current episode. \\ 
\textbf{Inference.} WiSE-FT~\cite{wortsman2022robust} showed that linearly interpolating zero-shot and fine-tuned weights recovers robustness under distribution shift. Hence, during inference, we interpolate between the pretrained and adapted network parts as $\theta_{ft} \leftarrow \alpha\,\theta_{\mathrm{ft}}+(1-\alpha)\,\theta_{\mathrm{pt}}$
where $\theta_{\mathrm{ft}} \in \phi_{\mathrm{ft}}$ and $\theta_{\mathrm{pt}} \in \phi_{\mathrm{pt}}$. 
\section{Experiments}
\subsection{Datasets and Evaluation Scheme}
\textbf{Datasets.} We evaluate HyperReID on our PAIReD dataset and on three existing object benchmarks that we adapt for ReID: CORe50~\cite{lomonaco2017core50}, EgoObjects~\cite{zhu2023egoobjects}, and ISAR~\cite{gorlo2024isar}.
\emph{PAIReD} is split into 137 training identities and 163 test identities. \emph{CORe50} contains 50 hand-held household objects from 10 categories; one tracklet per object and each session contains 550 tracklets. \emph{EgoObjects} consists of egocentric videos with instance-level box annotations; its evaluation split results in 11,534 tacklets of 2,214 instances across 82 categories. \emph{ISAR} renders 39 YCB object categories in Replica~\cite{replica19arxiv} and HM3D~\cite{puig2023habitat3} scenes. We split it into 20 training objects and 19 test objects. In our setting, the training and test object category sets are disjoint; every test object belongs to a category never seen during training. Further details on each dataset are provided in Supplementary material (\cref{dataset_details} and \cref{dataset_others}). \\
\textbf{Baselines.} As there are no established video object ReID methods, we consider a wide range of SOTA ReID methods which includes both image-based (VICP~\cite{huang2025vicp}, MGOR~\cite{Chen_2026_CVPR}, ADSR~\cite{10.1145/3746027.3755616} \textit{etc.}), and video-based (HAMoBE~\cite{hamobe-hierarchical-and-adaptive-mixture-of-biometric-experts-for-video-based-person-reid}, CLIMB-ReID~\cite{climb} \textit{etc.}). Following standard ReID protocols, we report Rank-1 (R1), Rank-5 (R5), Rank-10 (R10) accuracy, mean Average Precision (mAP), and mean Inverse Negative Penalty (mINP)~\cite{ye2021deep} as our primary evaluation metrics.
\subsection{Implementation Details}
We use CLIP-ViT L/14~\cite{pmlr-v139-radford21a} and SigLIP2 ViT-B/16~\cite{tschannen2025siglip} as our primary encoders. Each batch contains 16 identities, with 4 tracklets per identity. A clip takes one frame from each of 8 equal temporal segments~\cite{wang2019spatial}. We apply random resized cropping, horizontal flipping, color jitter, Gaussian blur, random erasing, and random down- and up-sampling that mimics the low-resolution appearance of long-range footage, exposing the model to this covariate shift during training; all augmentations are applied consistently across the frames of a clip. Crops are letterboxed and resized to
$224\times224$. We use AdamW with a learning rate of $3.5\times10^{-4}$ for the new modules and $1.75\times10^{-5}$ for the encoder weights, weight decay of $5\times10^{-4}$, 2 warm-up epochs followed by cosine decay, and 30 epochs of 100 iterations each. We sample $\lambda \sim \mathcal{U}(0, 1)$ for $\mathcal{L}_{\text{OOE}}$ and set $r = 16$, $\tau=0.1$, $\beta=0.25$, $\alpha=0.25$, $d = 128$ for routing code and the prototypes, $d_h = 256$ and  $d_c = 1536$. All the data generation and experiments were performed on a single NVIDIA B300 GPU with 288GB of memory.
\subsection{Quantitative Evaluation}
\begin{table}[!t]
\centering
\caption{\textbf{PAIReD evaluation} on the open-category split. The overall best result in each column is in \textbf{bold}, the second-best is \underline{underlined}, the highest results among supervised \colorbox{imgbest}{image} and \colorbox{vidbest}{video} baselines are highlighted, and methods evaluated across two backbones are shaded in \colorbox{cvprsection}{gray}.}
\label{tab1_indomain}
\renewcommand{\arraystretch}{1.15}
\setlength{\tabcolsep}{4.8pt}
\setlength{\aboverulesep}{0pt}
\setlength{\belowrulesep}{0pt}
\resizebox{\columnwidth}{!}{%
\begin{tabular}{llccccc}
\toprule
\rowcolor{tabheader}
\textbf{Method} & \textbf{Backbone} & \textbf{R1} $\uparrow$ & \textbf{R5} $\uparrow$ & \textbf{R10} $\uparrow$ & \textbf{mAP} $\uparrow$ & \textbf{mINP} $\uparrow$ \\
\midrule
\rowcolor{cvprsection}
\multicolumn{7}{l}{\textit{Zero-shot Foundation Models}} \\
\midrule
CLIP~\cite{pmlr-v139-radford21a}\venue{ICML'21}            & ViT-L/14 & 21.7 & 37.7 & 42.5 & 17.3 & 8.3  \\
SigLIP2~\cite{tschannen2025siglip}\venue{arXiv'25}            & ViT-B/16 & 29.2 & 46.2 & 49.1 & 26.3 & 14.5 \\
DINOv2~\cite{oquab2023dinov2}\venue{TMLR'24}             & ViT-B/14 & 17.0 & 32.1 & 38.7 & 17.6 & 9.6  \\
SapiensID 12M~\cite{kim2025sapiensid}\venue{CVPR'25}     & ViT-B/14 & 13.2 & 22.6 & 31.1 & 10.4 & 4.4  \\
\midrule
\rowcolor{cvprsection}
\multicolumn{7}{l}{\textit{Supervised Image Models}} \\
\midrule
TransReID~\cite{He_2021_ICCV}\venue{ICCV'21}             & ViT-B/16 & 30.2 & 48.1 & 52.8 & 29.0 & 18.4 \\
\rowcolor{cvprsection}
CLIP-ReID~\cite{li2023clip}\venue{AAAI'23}               & CLIP ViT-B/16 & 34.9 & 44.3 & 53.8 & 30.3 & 21.4 \\
\rowcolor{cvprsection}
CLIP-ReID~\cite{li2023clip}\venue{AAAI'23} & SigLIP2-B/16 & \cellcolor{imgbest}\underline{36.8} & \cellcolor{imgbest}49.1 & \cellcolor{imgbest}\underline{54.7} & \cellcolor{imgbest}33.2 & \cellcolor{imgbest}22.1 \\
ReNorm~\cite{nie2024rethinking}\venue{ECCV'24}           & ResNet-50 & 20.8 & 36.8 & 40.6 & 15.9 & 9.4  \\
BAU~\cite{cho2024generalizable}\venue{NeurIPS'24}        & ResNet-50 & 16.0 & 31.1 & 37.7 & 14.8 & 7.2  \\
CLIP-FGDI~\cite{zhao2025cilp}\venue{TIFS'25}             & CLIP ViT-B/16 & 23.6 & 42.5 & 48.1 & 18.5 & 15.7 \\
VICP~\cite{huang2025vicp}\venue{ICCV'25}                 & DINOv2 ViT-S & 13.2 & 27.4 & 43.4 & 15.3 & 10.5 \\
ADSR~\cite{10.1145/3746027.3755616}\venue{ACM MM'25}     & ResNet-50 & 19.8 & 34.9 & 36.8 & 18.2 & 8.7  \\
\rowcolor{cvprsection}
MGOR~\cite{Chen_2026_CVPR}\venue{CVPR'26}                & ViT-B/16 & 32.1 & \cellcolor{imgbest}49.1 & 51.9 & 30.6 & 19.9 \\
\rowcolor{cvprsection}
MGOR~\cite{Chen_2026_CVPR}\venue{CVPR'26} & SigLIP2-B/16 & 20.8 & 35.8 & 43.4 & 19.9 & 12.2 \\
\midrule
\rowcolor{cvprsection}
\multicolumn{7}{l}{\textit{Supervised Video Models}} \\
\midrule
TF-CLIP~\cite{tfclip}\venue{AAAI'24}                     & CLIP-ViT-B/16 & 29.2 & 45.3 & 49.1 & 27.4 & 16.6 \\
VSLA-CLIP~\cite{zhang2024cross}\venue{ECCV'24}           & CLIP ViT-B/16 & 29.2 & 47.2 & 50.9 & 29.4 & 18.7 \\
CLIMB-ReID~\cite{climb}\venue{AAAI'25}                   & CLIP-ViT-B/16 & 27.4 & 43.4 & 50.9 & 27.9 & 17.6 \\
\rowcolor{cvprsection}
HAMoBE~\cite{hamobe-hierarchical-and-adaptive-mixture-of-biometric-experts-for-video-based-person-reid}\venue{ICCV'25} & CLIP ViT-L/14 & \cellcolor{vidbest}\underline{36.8} & \cellcolor{vidbest}50.0 & 52.8 & 30.9 & 19.6 \\
\rowcolor{cvprsection}
HAMoBE~\cite{hamobe-hierarchical-and-adaptive-mixture-of-biometric-experts-for-video-based-person-reid}\venue{ICCV'25} & SigLIP2-B/16 & \cellcolor{vidbest}\underline{36.8} & 48.1 & \cellcolor{vidbest}\underline{54.7} & \cellcolor{vidbest}31.7 & 19.4 \\
\rowcolor{cvprsection}
CSIP-ReID~\cite{lin2026skeletons}\venue{AAAI'26} & CLIP \& SGT & 33.0 & 45.3 & 50.0 & 29.2 & 17.7 \\
\rowcolor{cvprsection}
CSIP-ReID~\cite{lin2026skeletons}\venue{AAAI'26} & SigLIP2-B/16 & \underline{36.8} & 49.1 & \cellcolor{vidbest}\underline{54.7} & \cellcolor{vidbest}31.7 & \cellcolor{vidbest}20.9	\\
\midrule
\rowcolor{cvprours}
\textbf{HyperReID* (Ours)} & CLIP ViT-L/14 & \underline{36.8} & \textbf{50.9} & \textbf{57.5} & \underline{33.4} & \underline{22.7} \\
\rowcolor{cvprours}
\textbf{HyperReID\textsuperscript{$\dagger$} (Ours)} & SigLIP2-B/16 & \textbf{42.5} & \underline{50.8} & \textbf{57.5} & \textbf{37.0} & \textbf{24.6} \\
\bottomrule
\end{tabular}%
}
\end{table}
\begin{table}[!t]
\centering
\caption{\textbf{Cross-dataset generalization results} of off-the-shelf models (top) and models trained on PAIReD (bottom). The overall best result in each column is in \textbf{bold}, and the second-best is \underline{underlined}. \textit{S} and \textit{M} denote Single- and Multi-Shot, respectively. * and $\dagger$ represent CLIP ViT L/14 and SigLIP2-B/16 as backbones respectively.}
\label{tab2_crossdataset}
\renewcommand{\arraystretch}{1.15}
\setlength{\tabcolsep}{2.5pt}
\setlength{\aboverulesep}{0pt}
\setlength{\belowrulesep}{0pt}
\resizebox{\columnwidth}{!}{%
\begin{tabular}{l cc cc cc cc cc}
\toprule
\rowcolor{tabheader}
& \multicolumn{2}{c}{\textbf{CORe50}} & \multicolumn{2}{c}{\textbf{EgoObjects}} & \multicolumn{2}{c}{\textbf{ISAR-S}} & \multicolumn{2}{c}{\textbf{ISAR-M}} & \multicolumn{2}{c}{\textbf{Average}} \\
\cmidrule(lr){2-3} \cmidrule(lr){4-5} \cmidrule(lr){6-7} \cmidrule(lr){8-9} \cmidrule(lr){10-11}
\rowcolor{tabheader}
\multirow{-2}{*}{\textbf{Method}} & \textbf{R1} $\uparrow$ & \textbf{mAP} $\uparrow$ & \textbf{R1} $\uparrow$ & \textbf{mAP} $\uparrow$ & \textbf{R1} $\uparrow$ & \textbf{mAP} $\uparrow$ & \textbf{R1} $\uparrow$ & \textbf{mAP} $\uparrow$ & \textbf{R1} $\uparrow$ & \textbf{mAP} $\uparrow$ \\
\midrule
\rowcolor{cvprsection}
\multicolumn{11}{l}{\textit{Off-the-shelf Pretrained Models}} \\
\midrule
CLIP-ReID~\cite{li2023clip}\venue{AAAI'23}                & 61.8 & 58.9 & 87.7 & 67.9 & 68.6 & 79.3 & 70.7 & 64.6 & 72.2 & 67.7 \\
SapiensID 12M~\cite{kim2025sapiensid}\venue{CVPR'25}      & 5.5  & 6.0  & 88.0 & 64.4 & 49.3 & 62.4 & 55.7 & 40.9 & 49.6 & 43.4 \\
\midrule
\rowcolor{cvprsection}
\multicolumn{11}{l}{\textit{Zero-Shot Transfer}} \\
\midrule
TransReID~\cite{He_2021_ICCV}\venue{ICCV'21}              & 62.9 & 59.1 & 91.0 & 76.9 & 69.3 & 81.4 & 72.1 & 68.8 & 73.8 & 71.6 \\
CLIP-ReID~\cite{li2023clip}\venue{AAAI'23}                & 80.7 & 81.9 & 87.0 & 67.1 & 70.7 & 81.8 & \underline{76.4} & 65.2 & 78.7 & 74.0 \\
DINOv2-B$_{\text{ft}}$~\cite{oquab2023dinov2}\venue{TMLR'24}     & 30.9 & 37.3 & 90.4 & 77.5 & 65.7 & 75.6 & 70.0 & 60.5 & 64.3 & 62.7 \\
ReNorm~\cite{nie2024rethinking}\venue{ECCV'24}            & 26.2 & 20.7 & \underline{91.1} & 71.4 & 42.1 & 58.5 & 64.3 & 49.6 & 55.9 & 50.1 \\
BAU~\cite{cho2024generalizable}\venue{NeurIPS'24}         & 11.6 & 9.5  & 84.8 & 56.0 & 58.6 & 70.8 & 59.3 & 54.9 & 53.6 & 47.8 \\
VICP~\cite{huang2025vicp}\venue{ICCV'25}                  & 0.4  & 2.5  & 79.2 & 49.4 & 15.0 & 29.7 & 38.6 & 23.2 & 33.3 & 26.2 \\
HAMoBE~\cite{hamobe-hierarchical-and-adaptive-mixture-of-biometric-experts-for-video-based-person-reid}\venue{ICCV'25} & 62.5 & 62.1 & 89.3 & 74.1 & 63.6 & 75.8 & 74.3 & 62.1 & 72.4 & 68.5 \\
ADSR~\cite{10.1145/3746027.3755616}\venue{ACM MM'25}      & 13.3 & 9.7  & 89.3 & 66.6 & 60.0 & 72.3 & 62.1 & 53.4 & 56.2 & 50.5 \\
MGOR~\cite{Chen_2026_CVPR}\venue{CVPR'26}                 & 68.2 & 70.2 & 90.8 & 78.4 & \underline{72.1} & \underline{82.8} & 71.4 & \underline{69.5} & 75.6 & 75.2 \\
CSIP-ReID~\cite{lin2026skeletons}\venue{AAAI'26}          & 63.1 & 70.6 & 89.6 & 74.0 & 65.7 & 78.2 & 74.3 & 65.6 & 73.2 & 72.1 \\
\midrule
\rowcolor{cvprours}
\textbf{HyperReID* (Ours)}                                        & \underline{81.1} & \underline{85.0} & \underline{91.1}& \underline{79.8} & 71.4 & 80.9 & 73.6 & \underline{69.5} & \underline{79.3} & \underline{78.8} \\
\rowcolor{cvprours}
\textbf{HyperReID\textsuperscript{$\dagger$} (Ours)}                                & \textbf{91.5} & \textbf{92.3} & \textbf{91.8} & \textbf{81.9} & \textbf{77.1} & \textbf{85.2} & \textbf{77.9} & \textbf{73.8} & \textbf{84.6} & \textbf{83.3} \\
\bottomrule
\end{tabular}%
}
\end{table}
\begin{figure}[t]
    \centering
    \includegraphics[width=\linewidth]{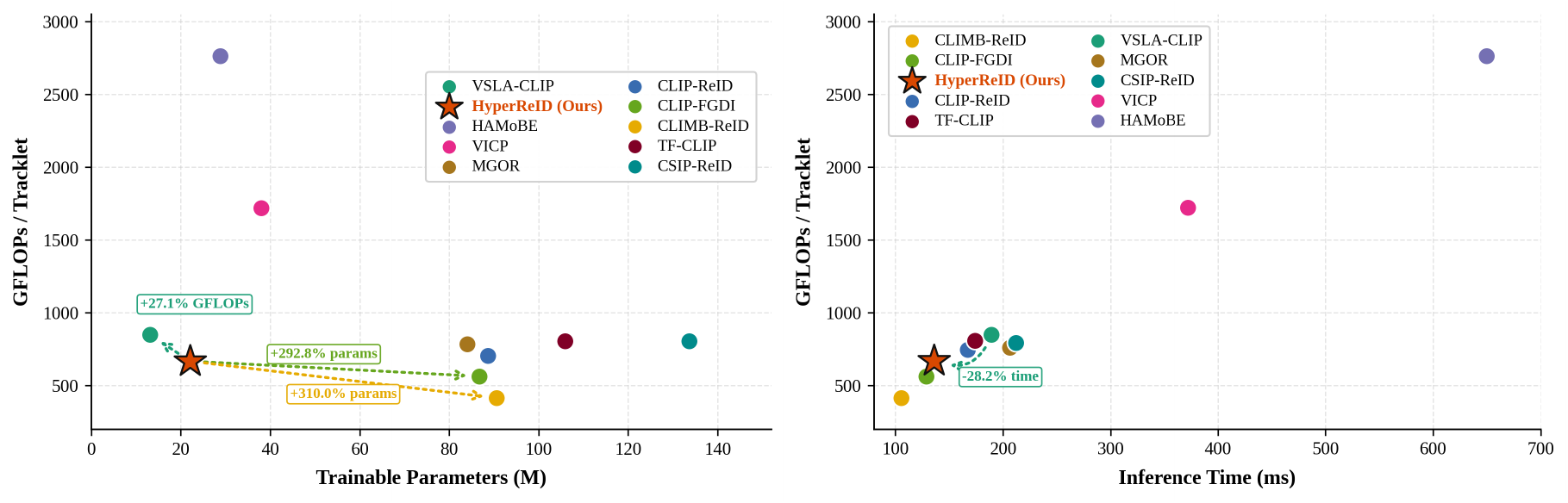} 
    \caption{\textbf{Cost analysis.} Compute (GFLOPs) vs.\ Trainable Parameters and inference time for {$\text{HyperReID}^{\dagger}$}, CLIP-based baselines, and the state-of-the-art image-based method. {$\text{HyperReID}^{\dagger}$} achieves the best efficiency trade-off (lower-left is better).}
    \label{cost_analysis}
\end{figure}
\textbf{PAIReD Evaluation.} Table~\ref{tab1_indomain} reports results on the PAIReD test set for two groups of methods: zero-shot foundation models and prior ReID methods trained on PAIReD. Image-based methods fail to generalize to unseen categories as static prompts (\eg, CLIP-ReID~\cite{li2023clip}) and style-invariance constraints (\eg, ReNorm~\cite{nie2024rethinking}, BAU~\cite{cho2024generalizable}) overfit to the priors of seen categories. Video-based methods model temporal dynamics through fixed adapters (\eg, TF-CLIP~\cite{tfclip}, VSLA-CLIP~\cite{zhang2024cross}), and HAMoBE~\cite{hamobe-hierarchical-and-adaptive-mixture-of-biometric-experts-for-video-based-person-reid} adds adaptive expert routing. Nevertheless, \textbf{HyperReID*} relatively improves R10 by $8.9\%$, mAP by $8.1\%$, and mINP by $15.82\%$ over HaMoBE on the same backbone. Additionally, \textbf{$\text{HyperReID}^{\dagger}$} benefits consistently from stronger backbones, resulting in a relative improvement of \textit{R1 by $15.4\%$}, compared with $0\%$ for HAMoBE, $11.5\%$ for CSIP-ReID, while MGOR drops relatively by $35.2\%$. As a result, \textit{both \textbf{HyperReID*} and \textbf{$\text{HyperReID}^{\dagger}$}} beat the strongest baselines.\\
In ~\cref{cost_analysis}, we demonstrate that among the CLIP-family methods, \textbf{$\text{HyperReID}^{\dagger}$} has the added benefit of the \textit{best trade-off between performance, parameter cost and inference speed} by measuring the cost of one embedding query tracklet consisting of 32 frames. \textbf{$\text{HyperReID}^{\dagger}$} trains only 22.1M parameters, about \textit{$4\times$ fewer}, and stays within 6\% of the per-tracklet latency of CLIP-FGDI and CLIMB-ReID. Conversely, VSLA-CLIP requires 27\% more compute and 39\% more inference time than \textbf{$\text{HyperReID}^{\dagger}$}. Additional evaluations and visualizations are in Supplementary~\cref{more_eval}.
\textbf{Zero-Shot Cross-Dataset Generalization.} In \cref{tab2_crossdataset}, we extend evaluation beyond surveillance views to three external benchmarks, CORe50, EgoObjects, and ISAR, whose capture domains and object categories are strictly disjoint from our training set and thus jointly tests domain and open-category generalization. We observe that standard domain-generalization methods and closed-set expert routing degrade under simultaneous shifts in domain and category. In contrast, \textbf{$\text{HyperReID}^{\dagger}$'s} regularized weight composition generalizes zero-shot across all three datasets with an average relative improvement of $7.5\%$ on R1 and $10.8\%$ on mAP. Beyond our architecture, \cref{tab:cross_dataset_top3} shows that existing ReID baselines trained on our \textbf{PAIReD} dataset match or outperform the same baselines trained on prior object datasets on every target benchmark, with mAP gains of up to $+9.9\%$ on EgoObjects (HAMoBE), $+8.0\%$ on ShopID10K, and $+40.0\%$ on CORe50 (MGOR).\\
\textbf{Comparison with the State of the Art.} In \cref{tab_isar_indomain}, to verify that our architectural gains are independent of PAIReD, we train HyperReID and top eight baselines on ISAR under three protocols, namely $V2V$, \textit{Single-Shot} and \textit{Multi-Shot} (explained in Supplementary~\cref{dataset_others}). \textbf{{$\text{HyperReID}^{\dagger}$}} achieves the \textit{best R1} in every setting and outperfors the strongest open-category baseline, MGOR, by $+2.1$, $+2.5$, and $+2.4$ on mAP points. These gains are largest when a single image represents an unseen object, which in turn boosts single-shot R1 by $+4.6$. In the multi-shot scenario, {$\text{HyperReID}^{\dagger}$} achieves $93.2\%$ R1 and ties the best V2V R1, whereas video baselines are at least $4\%$ behind in mAP.
\begin{table}[!t]
\centering
\caption{\textbf{Cross-dataset transfer} ($\text{Source} \rightarrow \text{Target}$) without training on the target domain. Best results per target domain are in \textbf{bold}, and second-best are \underline{underlined}.}
\label{tab:cross_dataset_top3}
\renewcommand{\arraystretch}{1.15}
\setlength{\tabcolsep}{7.5pt}
\setlength{\aboverulesep}{0pt}
\setlength{\belowrulesep}{0pt}
\resizebox{\columnwidth}{!}{%
\begin{tabular}{l cc cc}
\toprule
\rowcolor{tabheader}
& \multicolumn{2}{c}{\textbf{HAMoBE}} & \multicolumn{2}{c}{\textbf{MGOR}} \\
\cmidrule(lr){2-3} \cmidrule(lr){4-5}
\rowcolor{tabheader}
\multirow{-2}{*}{\textbf{Domains ($\text{Source} \rightarrow \text{Target}$)}} & \textbf{R1} $\uparrow$ & \textbf{mAP} $\uparrow$ & \textbf{R1} $\uparrow$ & \textbf{mAP} $\uparrow$ \\
\midrule
CUTE $\rightarrow$ ShopID10K                   & \underline{38.4} & \underline{30.3} & \underline{47.8} & \underline{36.0} \\
ISAR $\rightarrow$ ShopID10K               & 35.2 & 28.3 & 47.7 & 35.7 \\
\rowcolor{cvprours}
\textbf{PAIReD (Ours)} $\rightarrow$ ShopID10K & \textbf{43.9} & \textbf{34.3} & \textbf{55.9} & \textbf{44.0} \\
\midrule
CORe50 $\rightarrow$ EgoObjects                & 80.8 & \underline{64.2} & \underline{87.9} & 73.2 \\
ISAR $\rightarrow$ EgoObjects              & \underline{81.8} & 61.3 & \textbf{90.8} & \underline{77.0} \\
\rowcolor{cvprours}
\textbf{PAIReD (Ours)} $\rightarrow$ EgoObjects & \textbf{89.3} & \textbf{74.1} & \textbf{90.8} & \textbf{78.4} \\
\midrule
EgoObjects $\rightarrow$ CORe50                & \underline{58.7} & \underline{56.7} & \underline{36.9} & \underline{30.2} \\
ShopID10K $\rightarrow$ CORe50                 & 30.7 & 21.8 & 2.5  & 4.5  \\
\rowcolor{cvprours}
\textbf{PAIReD (Ours)} $\rightarrow$ CORe50    & \textbf{62.5} & \textbf{62.1} & \textbf{68.2} & \textbf{70.2} \\
\bottomrule
\end{tabular}%
}
\end{table}
\begin{table}[!t]
\centering
\vskip-9pt
\caption{\textbf{In-domain results on ISAR.} Best in \textbf{bold}, second \underline{underlined}. * and $\dagger$ represent CLIP ViT L/14 and SigLIP2-B/16 as backbones respectively.}
\label{tab_isar_indomain}
\renewcommand{\arraystretch}{1.15}
\setlength{\tabcolsep}{4.8pt}
\setlength{\aboverulesep}{0pt}
\setlength{\belowrulesep}{0pt}
\resizebox{\columnwidth}{!}{%
\begin{tabular}{l cc cc cc}
\toprule
\rowcolor{tabheader}
& \multicolumn{2}{c}{\textbf{V2V}} & \multicolumn{2}{c}{\textbf{Single-shot}} & \multicolumn{2}{c}{\textbf{Multi-shot}} \\
\cmidrule(lr){2-3} \cmidrule(lr){4-5} \cmidrule(lr){6-7}
\rowcolor{tabheader}
\multirow{-2}{*}{\textbf{Method}} & \textbf{R1} $\uparrow$ & \textbf{mAP} $\uparrow$ & \textbf{R1} $\uparrow$ & \textbf{mAP} $\uparrow$ & \textbf{R1} $\uparrow$ & \textbf{mAP} $\uparrow$ \\
\midrule
CLIP-ReID~\cite{li2023clip}\venue{AAAI'23} & \textbf{94.3} & 90.6 & 86.4 & 92.6 & 86.5 & \underline{89.1} \\
TF-CLIP~\cite{tfclip}\venue{AAAI'24}                     & 88.6 & 85.3 & 80.7 & 88.3 & \underline{88.6} & 79.9 \\
VSLA-CLIP~\cite{zhang2024cross}\venue{ECCV'24}           & 90.9 & 84.8 & 76.1 & 87.5 & 83.0 & 77.7 \\
CLIMB-ReID~\cite{climb}\venue{AAAI'25}                   & 89.8 & 86.0 & 79.5 & 89.0 & 87.5 & 76.5 \\
HAMoBE~\cite{hamobe-hierarchical-and-adaptive-mixture-of-biometric-experts-for-video-based-person-reid}\venue{ICCV'25}                 & 86.4 & 84.3 & 81.8 & 89.1 & 80.7 & 75.9 \\
VICP~\cite{huang2025vicp}\venue{ICCV'25}       & 86.4 & 77.8 & 79.5 & 85.9 & 75.0 & 70.8 \\
MGOR~\cite{Chen_2026_CVPR}\venue{CVPR'26}                & \textbf{94.3} & 91.1 & 88.6 & 93.6 &  88.6 & 86.9 \\
CSIP-ReID~\cite{lin2026skeletons}\venue{AAAI'26} & 90.9 & 86.2 & 76.1 & 86.3 & 89.8 & 79.2 \\
\midrule
\rowcolor{cvprours}
\textbf{HyperReID* (Ours)} & \textbf{94.3} & \textbf{93.6}	&\underline{90.9} & \underline{95.5}&	\underline{92.0} & \underline{89.2} \\
\rowcolor{cvprours}
\textbf{HyperReID\textsuperscript{$\dagger$} (Ours)} & \textbf{94.3} & \underline{93.2} & \textbf{93.2} & \textbf{96.1} & \textbf{93.2} & \textbf{89.3} \\
\bottomrule
\end{tabular}%
}
\end{table}
\subsection{Ablation Study}
\begin{figure}[!t]
    \centering
    \includegraphics[width=\linewidth]{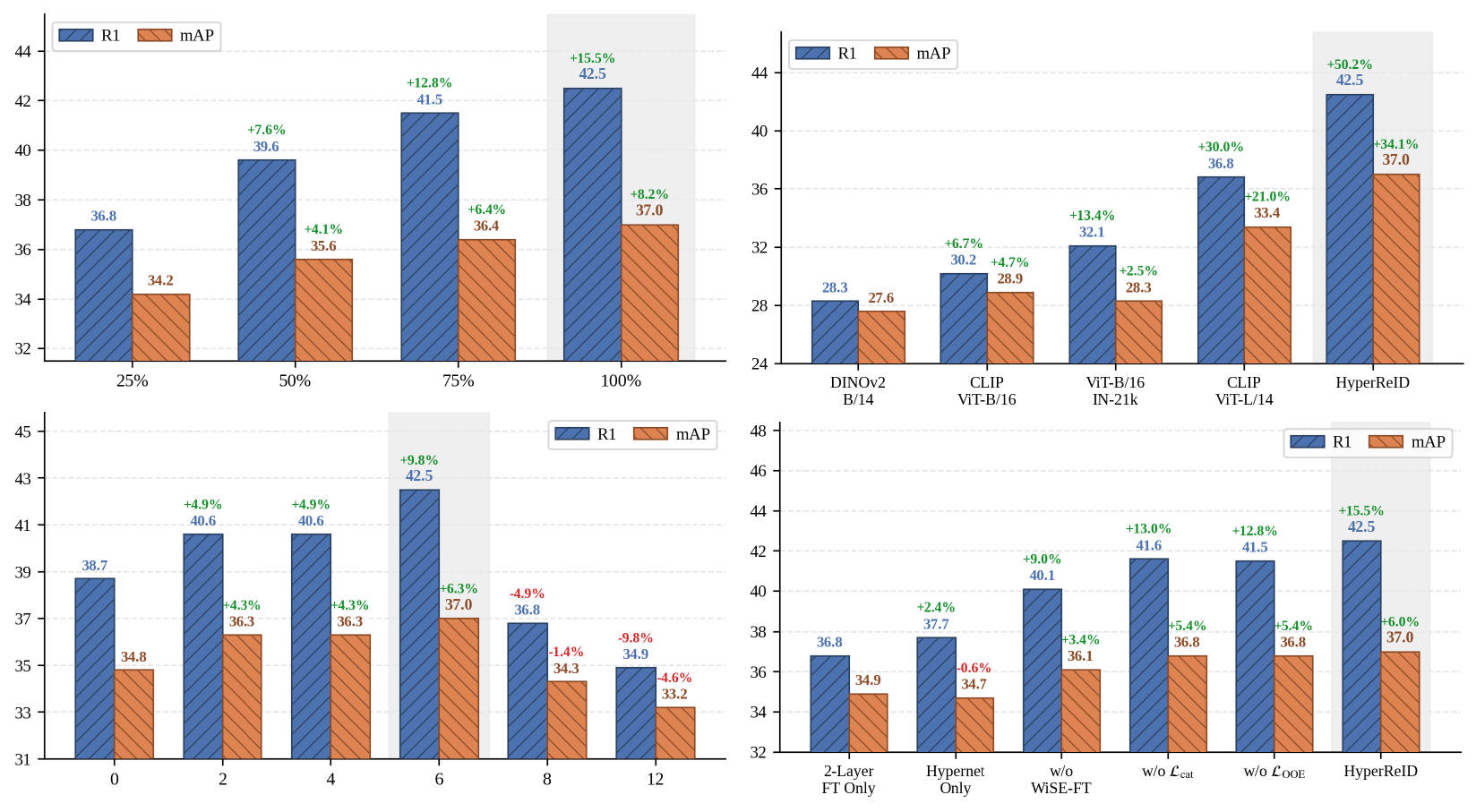} 
\vskip-10pt    
\caption{\textbf{Ablation and sensitivity analysis} on PAIReD: different training-data fractions (top left), different backbones (top right), number of adapters (bottom left), and components (bottom right).}
    \label{ablation1}
\end{figure}
In \cref{ablation1}, we analyze the design choices of {$\text{HyperReID}^{\dagger}$} across four different settings. In the top-left panel, we show that increasing the training dataset size improves our performance. In the top-right, we observe how different ReID backbones in HyperReID perform on PAIReD. In the bottom-left, varying the scope of LoRA adaptation across the number of adapters, which include the MHSA components and linear layers, reveals the optimal setting for open-category generalization (with more on LoRA in Supplementary~\cref{staticlora}). Finally, in the bottom-right, starting from a 2-layer fine-tuned backbone, naively introducing the hypernetwork alone yields limited gains, as unregularized category routing easily overfits. Similarly, applying only one of the proposed regularizers in isolation results in nearly identical, suboptimal performance; the full gain of HyperReID emerges only when the hypernetwork and all proposed losses are optimized jointly.  We present the ablation results on another held-out test set in Supplementary \cref{randomset}.
\section{Conclusion}
We addressed the challenge of open-category, cross-domain re-identification of carried objects in the wild. To advance this task, we introduced \textbf{PAIReD}, the first benchmark of carried-object tracklets containing diverse object categories and unconstrained surveillance viewpoints. We further proposed \textbf{HyperReID}, a novel hypernetwork-based ReID framework that dynamically synthesizes instance-discriminative adapter weights by composing learnable category bases. This compositional design allows HyperReID to represent categories never seen during training, resulting in strong zero-shot generalization on both in-domain and cross-domain benchmarks. Nonetheless, the basis composition remains bounded by the number and diversity of object categories seen during training. Future work could address this limitation by scaling to broader open-world taxonomies and exploring self-supervised or continual mechanisms for discovering and expanding object categories. Together, PAIReD and HyperReID take a concrete step toward universal, category-agnostic object re-identification.

\section{Acknowledgment}
This research is based upon work supported in part by the Office of the Director of National Intelligence (ODNI), Intelligence Advanced Research Projects Activity (IARPA), via 56000026C0026. The views and conclusions contained herein are those of the authors and should not be interpreted as necessarily representing the official policies, either expressed or implied, of ODNI, IARPA, or the U.S. Government. The U.S. Government is authorized to reproduce and distribute reprints for governmental purposes notwithstanding any copyright annotation therein.

{
    \small
    \bibliographystyle{ieeenat_fullname}
    \bibliography{main}
}

\clearpage
\setcounter{page}{1}
\maketitlesupplementary

\appendix

\setcounter{figure}{0}
\setcounter{table}{0}

\begin{bibunit}[ieeenat_fullname]
\makeatletter
\def\@extra@b@citeb{@supp}
\def\@extra@binfo{@supp}
\let\supp@backout\Hy@backout
\def\Hy@backout#1{{\let\@auxout\@mainaux\supp@backout{#1}}}
\let\supp@BRbackref\BR@backref
\def\BR@backref#1{\supp@BRbackref{#1\@extra@b@citeb}}
\def\backrefxxx#1#2#3{\hyperlink{#3}{#1}}
\makeatother

\section{Detailed View of PAIReD}\label{dataset_details}
\subsection{Dataset Structure}
\noindent \textbf{Benchmark Statistics and Protocols.}~\cref{tab:paired_stats} and ~\cref{tab:paired_categories} summarize the composition, splits, and evaluation protocols of PAIReD. The dataset comprises 300 object identities across 21 everyday categories and 1200 video tracklets, combining 940 close-range multi-camera sequences from MEVID~\cite{davila2023mevid} with 260 long-range sequences from BRIAR~\cite{cornett2023briar} captured at distances of 500\,m to 1000\,m. The training set contains 137 identities drawn from 70\% of the 14 seen categories, while the test set comprises 163 identities, including all 106 identities from 7 unseen categories (queries) and the remaining 57 held-out seen-category identities serving as gallery distractors. Following standard MEVID conventions, we define fixed query-gallery lists across three primary open-category settings. These are \textit{Video$\to$Video} which has 106 unseen queries against a mixed 432-tracklet gallery; \textit{CD$\to$CD} which has 52 close-distance queries to 401 close-distance gallery tracklets; \textit{LD$\to$CD} which has 93 long-distance queries to 453 close-distance gallery tracklets; and \textit{CD$\to$LD} which has 249 queries to 142 long-distance tracklets.\\
\begin{table}[!t]
\centering
\scriptsize
\caption{\textbf{PAIReD dataset statistics, splits, and evaluation protocols.} CD and LD represent Close-Distance (from MEVID) and Long-Distance (from BRIAR) respectively.}
\label{tab:paired_stats}
\renewcommand{\arraystretch}{1.08}
\setlength{\tabcolsep}{3.5pt}
\begin{tabular*}{\columnwidth}{@{\extracolsep{\fill}} l r @{}}
\toprule
\rowcolor{tabheader}
\textbf{Dataset Attribute / Split} & \textbf{Statistics} \\
\midrule
Total Identities / Categories & 300 / 21 \\
Total Tracklets  & 1,200 (940 + 260) \\
Total Frames  & 140,616\\
BRIAR Ranges (500-1000\,m) & 119 / 31 / 50 / 4 / 24 / 32 \\
\midrule
\rowcolor{cvprsection}
\multicolumn{2}{l}{\textit{Dataset Splits (Disjoint Identities)}} \\
\textbf{Train} & 137 IDs, 605 trk. (487 CD + 118 LD) \\
\textbf{Test}& 163 IDs, 595 trk. (453 CD + 142 LD) \\
\midrule
\rowcolor{cvprsection}
\multicolumn{2}{l}{\textit{Evaluation Protocols (Queries $\to$ Gallery)}} \\
\textbf{Video$\to$Video (\cref{tab1_indomain} Main Paper)} & 106 (70 CD + 36 LD) $\to$ 432 (340 CD + 92 LD) \\
\textbf{CD$\to$CD (\cref{tab_combined_results})} & 52 CD $\to$ 401 CD  \\
\textbf{LD$\to$CD (\cref{tab_combined_results})} & 93 LD $\to$ 453 CD \\
\textbf{CD$\to$LD (\cref{tab_combined_results})} & 249 CD $\to$ 142 LD  \\
\bottomrule
\end{tabular*}
\end{table}

\begin{table}[!t]
\centering
\scriptsize
\caption{\textbf{Per-category breakdown of PAIReD} across the 14 seen and 7 unseen categories.}
\label{tab:paired_categories}
\renewcommand{\arraystretch}{1.08}
\setlength{\tabcolsep}{3pt}
\begin{tabular*}{\columnwidth}{@{\extracolsep{\fill}} l r c | l r c @{}}
\toprule
\rowcolor{tabheader}
\textbf{Seen Category} & \textbf{IDs} & \textbf{Tracklets} & \textbf{Unseen Category} & \textbf{IDs} & \textbf{Tracklets} \\
\midrule
Backpack & 15 & 65 & Duffel bag & 12 & 60 \\
Beverage bottle & 4 & 24  & Hardshell case & 18 & 83  \\
Bicycle helmet & 19 & 69 & Hat & 22 & 70 \\
Book & 13 & 50  & Portable speaker & 15 & 58 \\
Cooler & 21 & 72  & Sports ball & 9 & 74  \\
Hand truck & 13 & 54  & Stroller & 15 & 53  \\
Jacket & 15 & 60  & Umbrella & 15 & 57  \\
\cmidrule(lr){4-6}
Mobile phone & 2 & 12  & \textbf{Total Unseen (7)} & \textbf{106} & \textbf{455} \\
Pet carrier & 17 & 61 & & & \\
Purse & 15 & 52 & & & \\
Shoes & 3 & 18 & & & \\
Skateboard & 23 & 78  & & & \\
Suitcase & 17 & 50  & & & \\
Tackle box & 18 & 80 & & & \\
\midrule
\textbf{Total Seen (14)} & \textbf{194} & \textbf{745 } & \textbf{Total Dataset (21)} & \textbf{300} & \textbf{1,200} \\
\bottomrule
\end{tabular*}
\end{table}

\subsection{Identity Consistency in Videos}
\begin{figure}[h]
    \includegraphics[width=\linewidth]{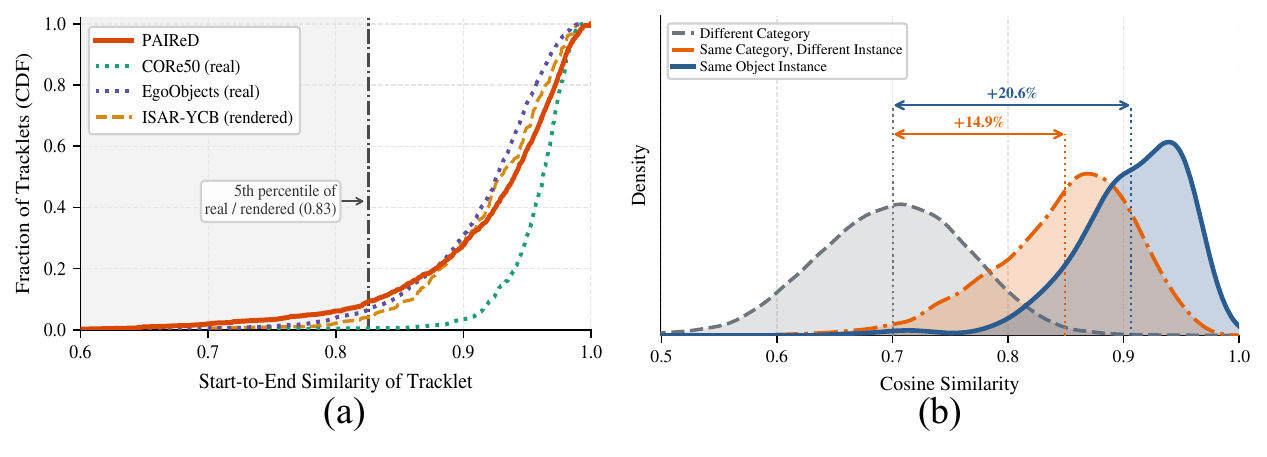} 
    \caption{\textbf{Identity preservation in the generated videos.} (a) Cumulative distribution of the similarity between the first and the last quarter of each tracklet, for PAIReD and for real (CORe50, EgoObjects) and rendered (ISAR-YCB) videos. (b) Distribution of the cosine similarity between pairs of the same category, and objects of different categories; dotted lines denote the medians.}
    \label{supp2}
\end{figure}
Since generative models are prone to artifacts, we run a post hoc analysis of the generated videos to assess instance identity consistency, covering two failure modes. In the first, identity drift, the object's identity changes between two frames $x_1$ and $x_2$ of the same video $V_i$. In the second, the generated object loses the identity features of its reference image. \\
In ~\cref{supp2} (a), we test whether an object keeps its appearance throughout a single tracklet. For each tracklet, the same frozen encoder compares the object crops from the first quarter with those from the last quarter. From the figure, \textit{we observe that the cumulative curves show that PAIReD tracklets are as stable as real and rendered video}. The PAIReD curve overlaps EgoObjects and ISAR almost everywhere. A small tail falls below the 5th percentile, which happens when the detector loses it.\\
In ~\cref{supp2} (b), we test whether an object keeps its identity across the videos it appears in, by comparing pairs of videos with a vision encoder. We impose a strict constraint on the detector so that the result best reflects its generation capability and avoids false negatives due to detector errors. On the 585 well-detected videos, two videos of the same object have a median cosine similarity of 0.91, compared with 0.86 for different objects of the same category and 0.70 for objects of different categories. We also found that same-object pairs are separated from different-category pairs with an AUC of 98.7, and from same-category pairs with an AUC of 78.5. \textbf{The generated objects therefore keep their identity across carriers and scenes.} Most of the remaining confusion is between similar-looking objects of the same category, which is the fine-grained setting the benchmark is meant to test.
\section{Stage 1 Extraction Pipeline}\label{stage1}
\subsection{Box-Crop Extraction in Detail}
\textbf{Step 1.} Every frame goes to Grounding-DINO with a fixed, category-free prompt, ``person . carried object . handheld object .
item . pushed object." The first phrase finds the carrier. The second describes the object only through its relation to the carrier. This gives us the person boxes and candidate object boxes.\\
\textbf{Step 2.} The carrier is the most confident person box in the frame. Object candidates are kept only if they score well enough on the object phrase, more than on the person phrase. They must also lie mostly inside the carrier's slightly enlarged box. Boxes that are essentially the person itself are rejected, as are boxes that cover most of the carrier. At training and test time, only the most confident frames of each tracklet are used, and a video with no detection falls back to full frames.\\
\textbf{Step 3.} The surviving boxes are linked into a single object track, using the same procedure as the category-prompted crops. The track starts from the most confident box and follows overlapping boxes across frames. It only jumps to a new location on a high-confidence detection, and short gaps are interpolated. The object is cropped from each frame with a small context margin, resulting in an object-only tracklet without any category information.
\subsection{Tracking and Cropping Quality Control}
\begin{figure}[h]
    \includegraphics[width=\linewidth]{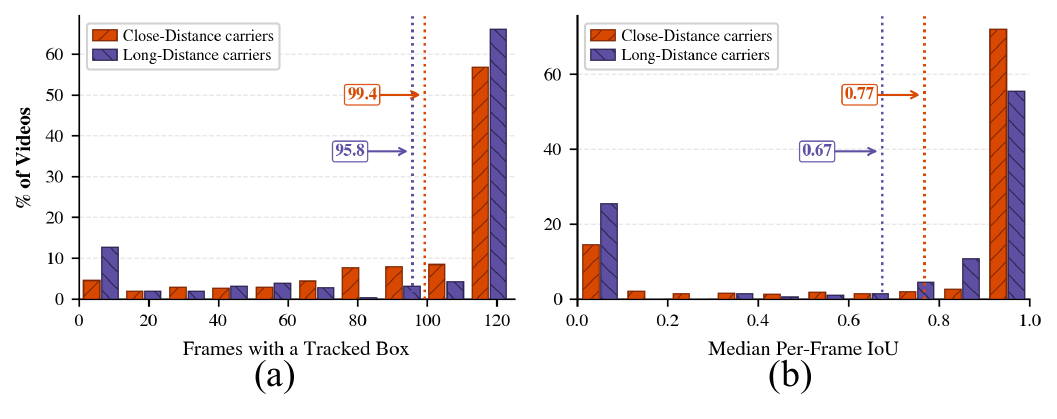} 
    \caption{\textbf{Cropping \& Tracking.} Here, we assess the quality of Stage-1 crops. (a) Number of frames out of 124 in which the tracker places a box on the object, per video. (b) Median per-frame IoU, per video, between the category-free track and track obtained with a category-specific prompt. Bars are grouped by carrier distance; dotted lines represent the means.
    }
    \label{supp3}
\end{figure}
In~\cref{supp3}~(a), we evaluate the temporal coverage of our Stage-1 detector and single-object tracker on the inserted object across the generated videos. Each video consists of 124 frames, and the object is tracked in approximately 100 frames per video on an average. The remaining untracked frames are primarily due to the object being fully occluded by the carrier, surrounding people, or background objects.\\
In~\cref{supp3}~(b), we ran the detector with the category-specific prompt to assess the accuracy of our detection. We show the per-frame IoU between category-specific and category-free tracks, which indicates that it is bimodal, i.e., \textit{78\% of videos agree at $\text{IoU} \ge 0.5$ with overall median $0.96$}, while the rest diverge when the category-free prompt locks onto the carrier or background distractors.
\section{Adaptation of Evaluation Datasets}\label{dataset_others}
\noindent\textbf{ISAR-YCB.} We repurpose ISAR~\cite{gorlo2024isar}, a multi-object instance segmentation and re-identification benchmark rendering YCB objects~\cite{calli2015benchmarking} across 11 tasks in Habitat, for video object ReID. Each task comprises one prompt scene and 1-5 evaluation scenes recorded along 400-frame trajectories at $1280\times720$ resolution. We treat each unique YCB instance across all tasks as a distinct identity. The resulting benchmark contains 186 tracklets across 42 scenes. Using the 140 evaluation-scene tracklets as queries, we formulate two cross-room video-to-image retrieval protocols: a \textit{single-shot gallery} containing one reference crop per identity from its first corresponding prompt scene, and a \textit{multi-shot gallery} comprising all multi-shot prompt annotations, alongside a standard video-to-video (\textit{V2V}) protocol. \textbf{ISAR thus evaluates small-object ReID under severe viewpoint shifts against sparse reference views captured in unseen rooms.}\\
\textbf{CORe50.} 
\begin{table*}[!t]
\centering
\scriptsize
\caption{\textbf{In-domain evaluation results} under three different protocols $CD\rightarrow CD$, $LD\rightarrow CD$ and $CD\rightarrow LD$. ($\uparrow$: higher is better). The overall best result in each column is in \textbf{bold}, and the second-best is \underline{underlined}. * indicates CLIP ViT L/14 as backbone and $^\dagger$ indicates SigLIP2-B/16 as backbone.}
\label{tab_combined_results}
\renewcommand{\arraystretch}{1.05}
\setlength{\tabcolsep}{1.2pt}
\begin{tabular*}{\textwidth}{@{\extracolsep{\fill}} l cccc cccc ccc cccc @{}}
\toprule
& \multicolumn{4}{c}{\textbf{CD $\to$ CD}} & \multicolumn{4}{c}{\textbf{LD $\to$ CD}} & \multicolumn{3}{c}{\textbf{CD $\to$ LD}} & \multicolumn{4}{c}{\textbf{Average}} \\
\cmidrule(lr){2-5} \cmidrule(lr){6-9} \cmidrule(lr){10-12} \cmidrule(lr){13-16}
\textbf{Method} & \textbf{R1$\uparrow$} & \textbf{R5$\uparrow$} & \textbf{mAP$\uparrow$} & \textbf{mINP$\uparrow$} & \textbf{R1$\uparrow$} & \textbf{R5$\uparrow$} & \textbf{mAP$\uparrow$} & \textbf{mINP$\uparrow$} & \textbf{R1$\uparrow$} & \textbf{R5$\uparrow$} & \textbf{mAP$\uparrow$} & \textbf{R1$\uparrow$} & \textbf{R5$\uparrow$} & \textbf{mAP$\uparrow$} & \textbf{mINP$\uparrow$} \\
\midrule
\rowcolor{cvprsection}
\multicolumn{16}{l}{\textit{Zero-shot Foundation Models}} \\
CLIP ViT-L/14~\cite{radford2021learning}\venue{ICML'21} & 42.3 & 75.0 & 36.3 & 21.3 & 12.9 & 24.7 & 12.2 & 6.1  & 10.4 & 25.3 & 19.2 & 21.9 & 41.7 & 22.6 & 13.7 \\
SigLIP2 B/16~\cite{tschannen2025siglip}\venue{arxiv'25} & 59.6 & 82.7 & 49.7 & 30.8 & 19.4 & 29.0 & 17.8 & 12.5 & 17.7 & 36.1 & 26.2 & 32.2 & 49.3 & 31.2 & 21.7 \\
DINOv2-B~\cite{oquab2023dinov2}\venue{TMLR'24} & 38.5 & 63.5 & 35.3 & 22.2 & 10.8 & 23.7 & 11.9 & 7.4  & 14.5 & 35.7 & 25.6 & 21.3 & 41.0 & 24.3 & 14.8 \\
SapiensID 12M~\cite{kim2025sapiensid}\venue{CVPR'25} & 28.8 & 53.8 & 25.7 & 13.9 & 6.5  & 17.2 & 6.6  & 3.1  & 6.4 & 16.5 & 12.6 & 13.9 & 29.2 & 15.0 & 9.9 \\
\midrule
\rowcolor{cvprsection}
\multicolumn{16}{l}{\textit{Supervised Image Models}} \\
TransReID~\cite{He_2021_ICCV}\venue{ICCV'21} & \underline{69.2} & \underline{90.4} & \underline{57.9} & 37.9 & 26.9 & 38.7 & 26.4 & 19.8 & 28.5 & 46.2 & 38.0 & 41.5 & 58.4 & 40.8 & 28.9 \\
CLIP-ReID~\cite{li2023clip}\venue{AAAI'23} & 63.5 & 88.5 & 55.8 & 37.2 & 20.4 & 40.9 & 24.9 & 20.0 & 23.7 & 44.2 & 34.9 & 35.9 & 57.9 & 38.5 & 28.6 \\
ReNorm~\cite{nie2024rethinking}\venue{ECCV'24} & 53.8 & 76.9 & 38.7 & 20.5 & 14.0 & 26.9 & 11.9 & 6.3  & 10.4 & 16.5 & 15.9 & 26.1 & 40.1 & 22.2 & 13.4 \\
BAU~\cite{cho2024generalizable}\venue{NeurIPS'24} & 40.4 & 69.2 & 32.2 & 12.8 & 5.4  & 17.2 & 9.0  & 6.0  & 8.4  & 20.1 & 15.2 & 18.1 & 35.5 & 18.8 & 9.4  \\
CLIP-FGDI~\cite{zhao2025cilp}\venue{TIFS'25} & 65.4 & 86.5 & 52.0 & 31.9 & 21.5 & 29.0 & 18.9 & 13.1 & 20.1 & 40.2 & 30.3 & 35.7 & 51.9 & 33.7 & 22.5 \\
VICP~\cite{huang2025vicp}\venue{ICCV'25} & 26.9 & 59.6 & 29.5 & 20.0 & 8.6  & 28.0 & 13.5 & 10.6 & 9.6  & 36.1 & 24.8 & 15.0 & 41.2 & 22.6 & 15.3 \\
ADSR~\cite{10.1145/3746027.3755616}\venue{ACM MM'25} & 46.2 & 82.7 & 42.8 & 23.5 & 14.0 & 23.7 & 12.1 & 6.2  & 16.1 & 29.7 & 22.8 & 25.4 & 45.4 & 25.9 & 14.9 \\
MGOR~\cite{Chen_2026_CVPR}\venue{CVPR'26} & 65.4 & \textbf{92.3} & 57.5 & 38.2 & \underline{28.0} & 38.7 & 27.6 & 20.9 & 30.1 & 47.0 & 39.2 & \underline{41.2} & 59.3 & 41.4 & 29.6 \\
\midrule
\rowcolor{cvprsection}
\multicolumn{16}{l}{\textit{Supervised Video Models}} \\
TF-CLIP~\cite{tfclip}\venue{AAAI'24} & 61.5 & 86.5 & 54.0 & 36.8 & 21.5 & 35.5 & 21.7 & 15.9 & 20.9 & 45.4 & 32.6 & 34.6 & 55.8 & 36.1 & 26.4 \\
VSLA-CLIP~\cite{zhang2024cross}\venue{ECCV'24} & 59.6 & 86.5 & 55.0 & 36.1 & 21.5 & 36.6 & 23.7 & 17.3 & 28.5 & 48.6 & 38.4 & 36.5 & 57.2 & 39.0 & 26.7 \\
CLIMB-ReID~\cite{climb}\venue{AAAI'25} & 59.6 & 88.5 & 54.7 & 37.3 & 22.6 & 33.3 & 22.5 & 14.7 & 22.5 & 47.8 & 35.0 & 34.9 & 56.5 & 37.4 & 26.0 \\
HAMoBE~\cite{hamobe-hierarchical-and-adaptive-mixture-of-biometric-experts-for-video-based-person-reid}\venue{ICCV'25} & 61.5 & 88.5 & 55.1 & 33.6 & 24.7 & 37.6 & 23.3 & 15.7 & 22.9 & 40.6 & 32.2 & 36.4 & 55.6 & 36.9 & 24.7 \\
CSIP-ReID~\cite{lin2026skeletons}\venue{AAAI'26} & 61.5 & \textbf{92.3} & 55.1 & 35.6 & 25.8 & 37.6 & 23.2 & 16.0 & 24.5 & 48.6 & 36.0 & 37.3 & 59.5 & 38.1 & 25.8 \\
\midrule
\rowcolor{cvprours}
\textbf{HyperReID* (Ours)} & 59.6 & 88.5 & 54.7 & \underline{38.5} & 26.9 & \textbf{46.2} & \textbf{29.4} & \textbf{22.0} & \underline{30.5} & \underline{53.0} & \underline{41.3} & 39.0 & \textbf{62.6} & \underline{41.8} & \underline{30.3} \\
\rowcolor{cvprours}
\textbf{HyperReID$^\dagger$ (Ours)} & \textbf{78.8} & \underline{90.4} & \textbf{64.8} & \textbf{44.6} & \textbf{29.0} & \underline{41.9} & \underline{28.7} & \underline{21.3} & \textbf{34.5} & \textbf{53.8} & \textbf{44.1} & \textbf{47.4} & \underline{62.0} & \textbf{45.9} & \textbf{33.0} \\
\bottomrule
\end{tabular*}
\end{table*}
CORe50~\cite{lomonaco2017core50} captures 50 hand-held household objects spanning 10 categories. Across 11 indoor and outdoor sessions with varying backgrounds and illumination. Using the official $128\times128$ crops, we define each physical object instance as an identity and form one tracklet per object-session pair, yielding 550 tracklets. For zero-shot transfer, we evaluate all 550 tracklets using an all-to-all video-to-video protocol, in which each query tracklet is matched against the remaining gallery tracklets. \textit{CORe50 closely mirrors our target setting and provides a rigorous test of fine-grained instance discrimination.}\\
\textbf{EgoObjects.} Derived from the official evaluation split of EgoObjects v1.0~\cite{zhu2023egoobjects}, this benchmark captures egocentric videos of everyday objects across short multi-video recording sessions that vary in background, lighting, camera distance, and motion. We retain both primary session objects and co-occurring background objects as identities so that secondary objects from the same session serve as hard same-background negatives, preventing models from relying on scene shortcuts. Tracklets are formed per instance within each video in temporal order. We also filter out $\sim$75 non-portable categories (e.g., furniture, fixtures, large appliances, vehicles, structures, and animals). The resulting evaluation set spans 2,214 identities, 11,534 tracklets, and 127,286 crops across 182 categories and 318 sessions. Evaluated under the same video-to-video protocol as CORe50, EgoObjects represents our largest and most diverse benchmark, testing scalability across thousands of identities under severe egocentric motion blur.
\section{Additional Evaluation}\label{more_eval}
\subsection{Randomized Train and Test Sets}\label{randomset}
\begin{table}[t]
\centering
\scriptsize
\caption{\textbf{Comparison of HyperReID against best baselines}  on a second, random category split across standard ReID metrics ($\uparrow$: higher is better). Best results in each column are in \textbf{bold} and second-best are \underline{underlined}.}
\label{tab:other_split_compare}
\renewcommand{\arraystretch}{1.1}
\setlength{\tabcolsep}{3.5pt}
\begin{tabular*}{\columnwidth}{@{\extracolsep{\fill}} l ccccc @{}}
\toprule
\rowcolor{tabheader}
\textbf{Method} & \textbf{R1} $\uparrow$ & \textbf{R5} $\uparrow$ & \textbf{R10} $\uparrow$ & \textbf{mAP} $\uparrow$ & \textbf{mINP} $\uparrow$ \\
\midrule
CLIP-ReID~\cite{li2023clip}\venue{AAAI'23} & \textbf{39.0} & 54.0 & 58.0 & 35.9 & 24.2 \\
VICP~\cite{huang2025vicp}\venue{ICCV'25} & 13.0 & 32.0 & 51.0 & 16.1 & 10.9 \\
HAMoBE~\cite{hamobe-hierarchical-and-adaptive-mixture-of-biometric-experts-for-video-based-person-reid}\venue{ICCV'25} & 27.0 & 50.0 & 61.0 & 27.9 & 15.1 \\
CSIP-ReID~\cite{lin2026skeletons}\venue{AAAI'26} & 37.0 & \underline{58.0} & \underline{62.0} & 35.0 & 21.6 \\
MGOR~\cite{Chen_2026_CVPR}\venue{CVPR'26} 	&36.0 & 49.0 & 60.0 & 35.4 & 22.6 \\	
\rowcolor{cvprours}
\textbf{HyperReID* (Ours)} & \textbf{39.0} & \underline{58.0} & 61.0 & \underline{37.5} & \underline{24.8} \\
\rowcolor{cvprours}
\textbf{HyperReID$^\dagger$ (Ours)} & \textbf{39.0} & \textbf{60.0} & \textbf{63.0} & \textbf{40.5} & \textbf{27.6} \\
\bottomrule
\end{tabular*}
\end{table}
To test whether the advantage of HyperReID depends on a particular choice of $S_{train}$ and  $S_{test}$, we draw a second, random split of the categories and compare HyperReID with the strongest baselines in ~\cref{tab:other_split_compare}. 
We observe that in this split too, both \textbf{HyperReID*} and \textbf{HyperReID$\dagger$} are better than the baselines.
\subsection{LoRA Ablation}\label{staticlora}
\begin{figure}[h]
    \includegraphics[width=\linewidth]{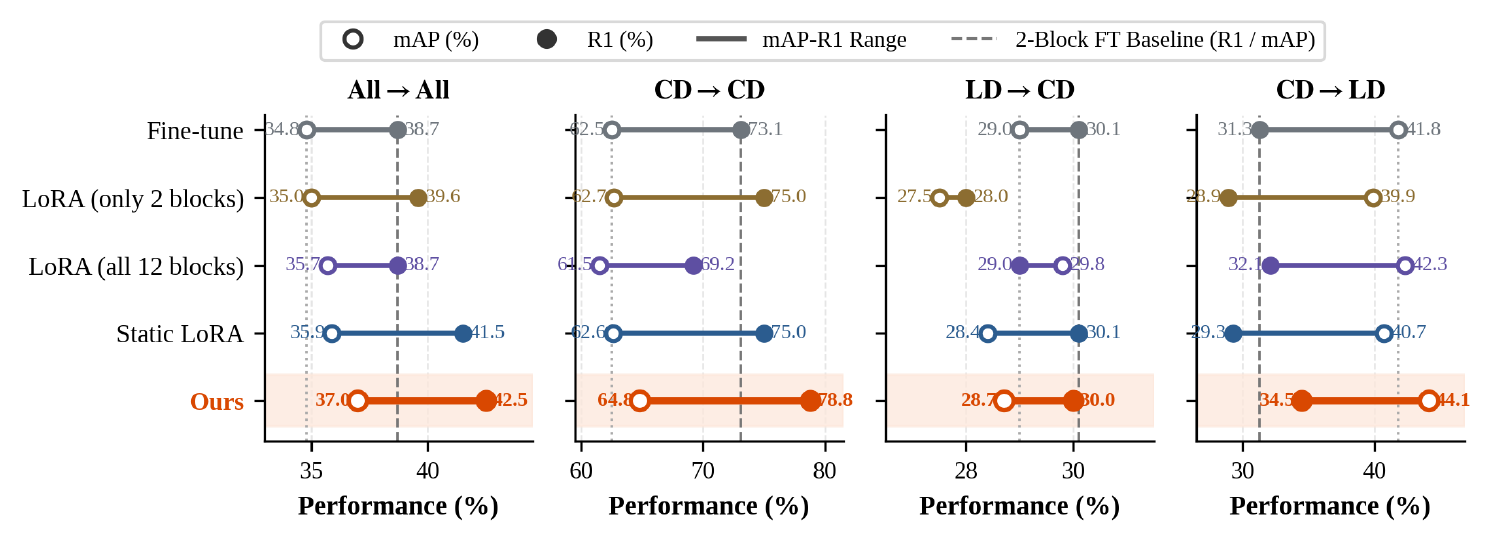} 
    \caption{\textbf{Study on LoRA Adaptation.} We compare HyperReID against fine-tuning and static LoRA with the SigLIP2-B/16, on the main protocol (All$\rightarrow$All) and by capture distance. We demonstrate that the existing standard LoRA does not perform well on ReID. Here CD represents Close-Distance, LD represents Long-Distance, Filled circles represent R1, and open circles represent mAP.}
    \label{supp4}
\end{figure}
\begin{figure*}[!t]
    \centering
    \includegraphics[width=\textwidth]{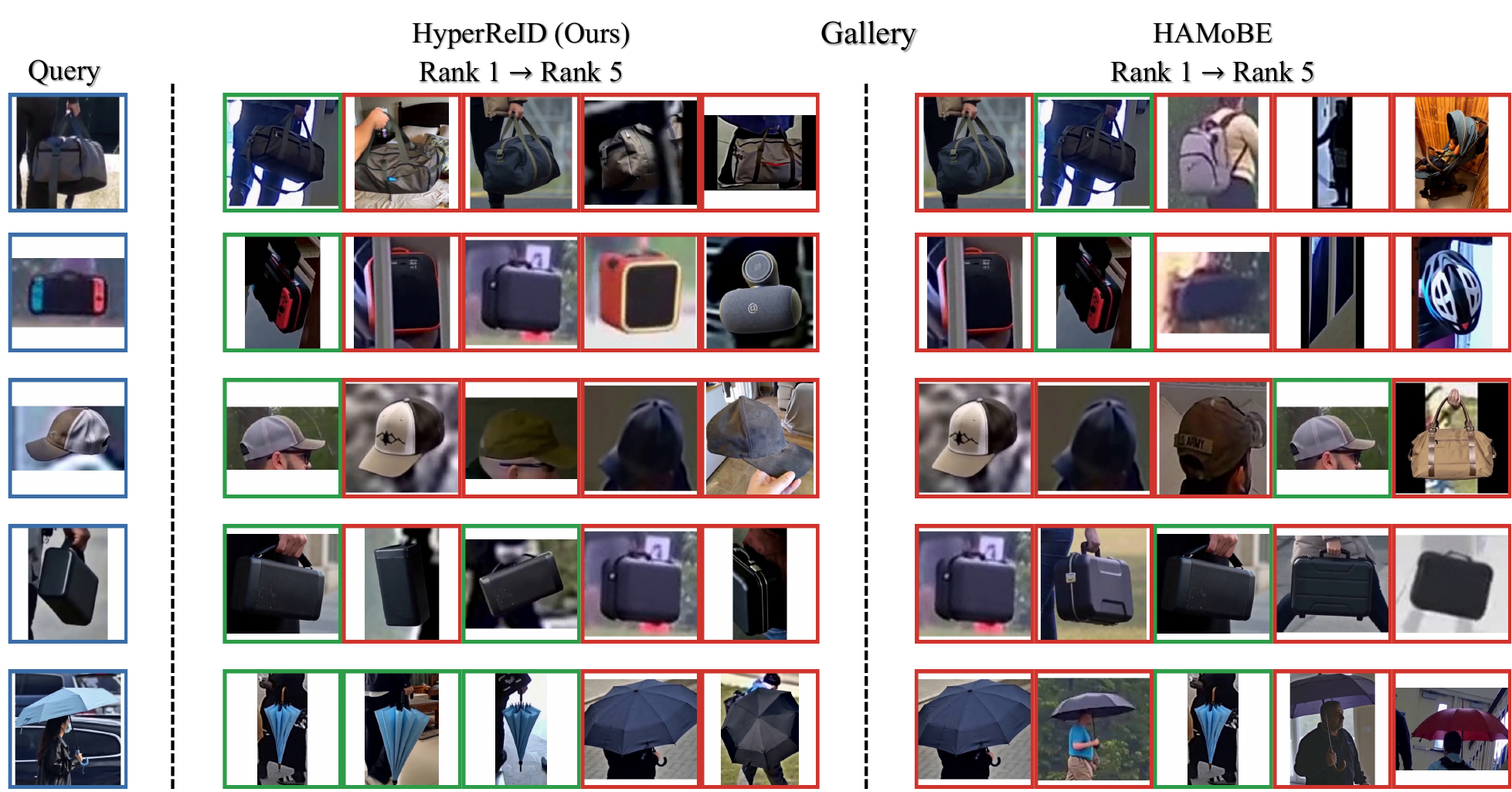} 
    \caption{\textbf{Visualization of ReID Retrieval.} Top-5 retrievals of HyperReID and HAMoBE for give PAIReD queries. We sample individual frames from the retrieved videos to demonstrate retrieval performance relative to the best baseline. Green and red denote correct and incorrect matches, respectively. \textit{The first two rows show long-distance samples and the bottom three show close-distance samples.}}
    \label{supp1}
\end{figure*}
We also compare against category-agnostic static LoRA controls under identical backbones, losses, and schedules. As illustrated in~\cref{supp4}, generating tracklet-specific adapters via our hypernetwork achieves the highest R1 and mAP under the main open-category protocol $\text{All}\to\text{All}$ and delivers superior performance in specific cross-distance scenarios. Specifically, in close-to-close settings, HyperReID outperforms static LoRA by $2.2\%$ mAP and $3.8\%$ R1. When evaluating severe viewpoint and scale shifts from close-range gallery instances to long-distance query tracklets ($\text{CD}\to\text{LD}$), the necessity of dynamic weight generation becomes especially pronounced, surging to $34.5\%$ mAP and $44.1\%$ R1 compared to static LoRA ($29.3\%$ mAP, $40.7\%$ R1). While static alternatives remain comparable in certain reverse conditions (e.g., $\text{LD}\to\text{CD}$), these consistent gains confirm that conditioning adapter parameters via our hypernetwork is vital for HyperReID
\subsection{Quantitative Piecewise Evaluation}
In ~\cref{tab_combined_results}, we evaluated under the video-to-video protocol across close-to-close ($\text{CD}\to\text{CD}$), long-to-close ($\text{LD}\to\text{CD}$), and close-to-long ($\text{CD}\to\text{LD}$) settings; HyperReID consistently outperforms all foundation, image, and video baselines. Specifically, in $\text{CD}\to\text{CD}$, our method achieves top-tier results with $78.8\%$ R1 and $64.8\%$ mAP, outperforming the strongest second-best baselines by $+13.8\%$ in R1 and $+6.9\%$ in mAP. Under severe cross-distance and resolution shifts ($\text{LD}\to\text{CD}$), HyperReID leads with $29.0\%$ R1 and $28.7\%$ mAP. Furthermore, in the challenging $\text{CD}\to\text{LD}$ regime, it reaches $52.6\%$ R1 and $53.9\%$ mAP, surpassing competing approaches and demonstrating superior robustness to scale and viewpoint variations.
\subsection{Visualization of Performance}\label{viz_perf}
~\cref{supp1} shows the retrieval advantages of HyperReID under both the close and far range videos. Compared to the baseline, HyperReID achieves better object features by relying less on the carrier's pose, orientation, etc. It also extracts more discriminative descriptions of the target object instance from distance-unrelated features, thereby making the identity features more robust across different settings. HyperReID ranks a different object of similar appearance first; in three of five rows, HAMoBE also returns objects of other categories (e.g., a backpack and a stroller for a duffel-bag query).
\clearpage
{\small\putbib[main]}
\end{bibunit}
\end{document}